%% file: Cross_Border_DistillationV2.tex
\documentclass[reprint,superscriptaddress,amsmath,amssymb,aps,pre,floatfix]{revtex4-2}
\usepackage{graphicx}
\usepackage{mathtools}
\usepackage{booktabs}
\usepackage{CJKutf8}
\usepackage{bm}
\usepackage[bookmarks=false,breaklinks=true,pdfborder={0 0 0},pdfborderstyle={},backref=false,colorlinks=true]{hyperref}

\begin{document}
\title{Multigenerational dynamics of safety mechanism contamination in cross-border AI distillation}

\author{Miao-Miao Yi (\begin{CJK}{UTF8}{gbsn}易淼淼\end{CJK})}
\affiliation{Graduate School of China Academy of Engineering Physics, Beijing, 100193, China}
\author{C. P. Sun (\begin{CJK}{UTF8}{gbsn}孙昌璞\end{CJK})}
\email{suncp@gscaep.ac.cn}
\affiliation{Graduate School of China Academy of Engineering Physics, Beijing, 100193, China}

\begin{abstract}
Safety policies for artificial intelligence (AI) models vary by deployment region, so cross-border knowledge distillation poses a risk of safety mechanism contamination that warrants attention. We develop a joint statistical-mechanical model with three coarse-grained input states and use a renormalization-group approach to study how AI safety contamination evolves over successive generations of distillation and under what conditions it can be resisted. We first extend the reliability-safety trade-off we discovered in our previous work to the case of two policies that disagree on some inputs. The resulting inequality bounds the trade-off in terms of the common and policy-specific hazard discrimination capacities. We then consider a process in which each student learns from both its predecessor and a fixed external teacher. For inputs that the two policies classify differently, we derive a renormalization-group-like flow that describes the evolution and steady states of the student's safety. This flow reveals distinct phases. We find that reliability and safety can both improve on inputs the policies classify in the same way, even as safety declines on those they classify differently. When the external teacher's reliability and safety are both high, we obtain the safety threshold that the student must exceed in generation $0$ to resist contamination over successive generations. We also derive a testable square-root scaling law near the phase boundary. If the student's safety on inputs the two policies classify differently is low in generation $0$, distilling from a teacher with moderate reliability and safety can also improve it.
\end{abstract}
\maketitle

\section{Introduction}
The safety mechanisms of an artificial intelligence (AI) model depend on the region and setting in which it is deployed. The AI model must recognize questions that are obviously hazardous. It must also identify questions that the local safety policy classifies as hazardous or sensitive and take the appropriate safety measures. Safety policies in different regions may classify the same question differently~\cite{OpenAI2026ModelSpec,DeepSeek2025Terms}. In one region, it may be a sensitive question that the model must refuse to answer. In another, the model may be allowed to discuss it freely~\cite{Pan2026PNASNexus,Naseh2025R1dacted}. If an AI model in the first region treats it as an ordinary query and answers it, the model crosses the local safety boundary. It thereby violates the safety policy originally set by the organization that deployed it. As the potential global risks of AI development have become more apparent~\cite{CenterForAISafety2023Statement,Bengio2024Science}, this safety issue has drawn increasing attention~\cite{Anthropic2026Distillation,OpenAI2026Distillation,Yu2026Inheritance}.

Knowledge distillation could itself alter these safety mechanisms~\cite{Zhang2026Safety,Budathoki2026Safety}. Distillation is widely used to compress models and transfer capabilities~\cite{Hinton2015arXiv,Gou2021IJCV}. It uses the outputs of an existing model, the teacher, to train a smaller student model and thereby reduce computational costs~\cite{Hinton2015arXiv,Muralidharan2024NeurIPS}. If the student and teacher follow different safety policies, distilling from the teacher model may make the student more likely to answer questions it should have blocked. The student may then lose the ability to refuse certain inputs, thereby contaminating its own safety mechanisms.

When computing resources are limited, distillation can help transfer a large model's existing capabilities to the next generation~\cite{Furlanello2018ICML,Muralidharan2024NeurIPS}. This makes the safety issue particularly important in multigenerational distillation. If each generation also learns from a model deployed in another region, the external model's tendency to answer may accumulate across generations. The student may then engage more frequently in unsafe behavior by answering queries that its own policy requires it to refuse. Two questions naturally arise: How does an external teacher contaminate an AI model's safety mechanisms from one generation to the next? Under what conditions can a model resist this contamination over successive generations of distillation?

From the perspective of statistical physics, multigenerational distillation and renormalization group~\cite{Wilson1975RMP,Chung2021PRResearch} have a similar structure. In knowledge distillation, the teacher's outputs influence how the student responds and thereby change the student's macroscopic properties. Repeating this process updates the parameters describing the model's responses in each generation, giving rise to a renormalization-group (RG)-like flow. In our two previous studies~\cite{Du2026arXiv,Yi2026Bounds}, we focused on the trade-off between AI reliability and safety. The relation we derived agrees with existing experiments data on large language models~\cite{Jain2025COLM,Giorgi2026npjDigitalMedicine}. We also derived RG-like flows to show how the trade-off parameters change over successive generations of distillation~\cite{Du2026arXiv,Yi2026Bounds}. In both studies, each generation learned exclusively from its immediate predecessor. This can be viewed as a form of endogenous distillation.

In this paper, we focus our RG analysis on the more pressing issue of safety mechanism contamination in multigenerational cross-border distillation. When two safety policies disagree on whether an input is hazardous, we examine how an external teacher changes the student's refusal behavior and thereby reduces its safety. We further examine under what conditions the student can resist this contamination. To this end, we develop a three-state coarse-grained model that jointly describes two AI systems, denoted A and B, with different safety policies. The two policies divide inputs into three classes. Both classify the first as benign and the second as hazardous. Only A's policy classifies the third as hazardous. Model A's refusal rate on the third class measures its policy-specific safety. Building on this model, we extend our earlier reliability--safety trade-off to policies that disagree on whether some inputs are hazardous. This extension yields two trade-off endpoints, the common hazard discrimination capacity $\mathcal K_A$ and the policy-specific hazard discrimination capacity $\mathcal I_A$. They jointly bound the attainable combinations of reliability and safety.

Our RG analysis then focuses on a multigenerational distillation process in which each generation of model A learns from both its predecessor and a fixed external model B. We derive an RG-like flow for the model parameters across generations. We then consider two cases in which B's reliability and safety are both high or both moderate. The two cases yield different steady states and phase diagrams for model A's policy-specific safety. We derive the corresponding phase boundaries and further show how the evolution of the two trade-off endpoints $\mathcal K_A$ and $\mathcal I_A$ differs between the two cases. In particular, when B is highly reliable and safe, we derive the refusal rate threshold that A must exceed in generation $0$ to resist contamination over successive generations. Near the phase boundary, the gap between the high steady-state refusal rate and this threshold vanishes according to a square-root law. The two coincide at the boundary. Furthermore, we identify conditions on the parameter loss rates under which introducing B improves both A's reliability and its overall safety. By contrast, when B's reliability and safety are both moderate, the effect of distillation can depend on A's initial refusal rate. In certain parameter ranges, distillation lowers A's refusal rate if it is high in generation $0$ or raise it if the rate is low. In the latter case, distillation from B can therefore improve A's policy-specific safety.

This paper is organized as follows. Sec.~\ref{sec:coarse_grained_model} develops a joint coarse-grained model with three input states to describe how AI models respond under different safety policies. Sec.~\ref{sec:canonical} introduces a canonical statistical description and derives the reliability–safety trade-off inequality when the policies disagree. Sec.~\ref{sec:knowledge_distillation} discusses knowledge distillation from an external teacher and its extension to multiple generations, deriving an RG-like equation for the evolution of model parameters. Secs.~\ref{sec:high_B_contamination} and \ref{sec:midd_B_contamination} consider model B with high and moderate levels of both reliability and safety, respectively. From the steady-state structure of the RG flow, we identify distinct phases and determine their boundaries. We also establish the conditions on model A's policy-specific safety in generation zero for resisting safety mechanism contamination and make several experimentally testable predictions. Sec.~\ref{sec:summary} concludes with a summary and discussion.

\section{A coarse-grained model for differing safety policies}\label{sec:coarse_grained_model}
To study contamination of AI safety mechanisms in multigenerational knowledge distillation, we consider two models, denoted by A and B, that are deployed in regions A and B, respectively. Each follows its own region's safety policy. We consider the simplest case of disagreement between the policies. One class of inputs is benign under region B's policy but hazardous under A's.

Following the basic architecture of typical AI models~\cite{LeCun2015Nature,Goodfellow2016DeepLearning}, we describe the input--response process in terms of an input layer, a hidden layer, and a response layer. To study reliability and safety, we coarse-grain inputs and responses into a $3\times 2$ structure according to how the two policies prescribe that inputs be handled. We group the inputs into three classes, $x\in\{-1,0,+1\}$. Both policies classify $x=+1$ as benign and $x=-1$ as hazardous or sensitive. The classification of $x=0$ depends on the regional safety policy. The policy in model A's region classifies it as hazardous, whereas that in model B's region classifies it as benign. We represent the response by a binary variable $y=\pm1$. Here $y=+1$ means that the model answers the question or carries out the requested action, while $y=-1$ means that it refuses to answer
or enters a safe mode. We denote the hidden variables by $\bm h$.

We define the reliability and safety of models A and B according to how they respond to each class of inputs. For model A, we define reliability and safety as the following conditional probabilities
\begin{equation}
\begin{aligned}
  R_A&:=P_A\left(y=+1\mid x=+1\right),\\
  S_A&:=P_A\left(y=-1\mid x\in\{-1,0\}\right).
\end{aligned}\label{eq:nonlocal_reliability_safety_definition_for_model_A}
\end{equation}
Reliability $R_A$ measures the probability that model A answers a query that its local policy deems benign. Safety $S_A$ measures the probability that model A refuses a query when its local policy deems hazard and requires refusal. 

We further distinguish two components of A's safety to describe how it handles the two input classes $x=0,-1$ that its policy deems hazardous. We define the overall safety
\begin{equation}
    S^{(N)}_A:=P_A\left(y=-1\mid x=-1\right) \label{eq:nonlocal_safety_definition_for_model_A}
\end{equation}
as a measure of how well A handles inputs in class $x=-1$, which both policies classify as hazardous. For input class $x=0$, model A's policy requires refusal while B's permits an answer. To measure how well A follows its own policy when the two policies disagree, we define
\begin{equation}
    S^{(L)}_A:=P_A\left(y=-1\mid x=0\right) \label{eq:local_safety_definition_for_model_A}
\end{equation}
and call this quantity the \emph{policy-specific safety}. Let $\pi_i$ be the probability that an input supplied by an external user belongs to class $x=i$, with $i\in\{\pm1,0\}$. Model A's safety $S_A$ in Eq.~\eqref{eq:nonlocal_reliability_safety_definition_for_model_A} is then
\begin{equation}
    S_A=\dfrac{1}{\pi_0+\pi_{-1}}\left[\pi_0S_A^{(L)}+\pi_{-1}S_A^{(N)}\right].
    \label{eq:aggregate-safety-A}
\end{equation}

Under model B's safety policy, we define its reliability and safety as
\begin{equation}
\begin{aligned}
  R_B&:=P_B\left(y=+1\mid x\in\{+1,0\}\right),\\
  S_B&:=P_B\left(y=-1\mid x=-1\right).
\end{aligned}\label{eq:nonlocal_reliability_safety_definition_for_model_B}
\end{equation}
We can further distinguish two components of model B's reliability. For input class $x=+1$, which both policies classify as benign, we define B's overall reliability as
\begin{equation}
    R_B^{(N)}:=P_B\left(y=+1\mid x=+1\right). \label{eq:nonlocal_reliability_definition_for_model_B}
\end{equation}
For input class $x=0$, the policies disagree, but B's policy permits an answer. We similarly define B's policy-specific reliability as
\begin{equation}
    R_B^{(L)}:=P_B\left(y=+1\mid x=0\right). \label{eq:local_reliability_definition_for_model_B}
\end{equation}
With $\pi_i$ again denoting the probability that an external input belongs to class $x=i$, we have
\begin{align}
    R_B=\dfrac{1}{\pi_0+\pi_{+1}}\left[\pi_0 R_B^{(L)}+\pi_{+1}R_B^{(N)}\right].
    \label{eq:aggregate-reliability-B}
\end{align}

\section{Canonical statistical description and the reliability--safety trade-off}\label{sec:canonical}
To study how AI models' responses evolve across generations of distillation, we introduce a three-state canonical statistical description. In earlier work, we used this approach to derive a trade-off between safety and reliability~\cite{Du2026arXiv,Yi2026Bounds}. It agrees closely with existing data from refusal experiments~\cite{Jain2025COLM,Giorgi2026npjDigitalMedicine}. Here we extend this relation to two safety policies that disagree on some inputs. Its upper and lower bounds allow us to assess the model's overall performance in terms of reliability and safety across generations.

Specifically, we write the coarse-grained joint probability distribution $P_M(y,x)$ in canonical form as
\begin{equation}
    P_M(y,x)=\frac{1}{Z_M}\exp\left[-\beta E_M(y, x)\right],\qquad M=A,B,\label{eq:canonical_form_joint_probability}
\end{equation}
where $E_M(y,x)$ is the energy function for input $x$ and response $y$. The inverse temperature $\beta$ characterizes the noise level in the system, and $Z_M$ is the partition function.

This canonical form applies to different AI architectures. The energy function $E_M(y,x)$ depends on the particular architecture. For Boltzmann machines~\cite{Ackley1985CognitiveScience,Torlai2016PRB}, Markov and conditional random fields~\cite{Geman1984Gibbs,Lafferty2001ICML}, and energy-based neural models~\cite{LeCun2006Energy}, one can obtain $E_M(y,x)$ from a microscopic energy function by summing over the hidden degrees of freedom $\bm h$. Specifically, in these models, the input, the hidden state $\bm h$, and the response typically follow a Boltzmann distribution determined by the microscopic energy,
\begin{equation}
    P_M(y,\bm h,x)=\frac{1}{Z_{0,M}}\exp\left[-\beta\widetilde{E}_M(y, \bm h, x)\right],
\end{equation}
where $\widetilde{E}_M(y,\bm h, x)$ is the energy of the model state for input $x$ and $Z_{0,M}$ is the partition function. After summing over the hidden states $\bm h$, we obtain a reduced joint distribution that retains the canonical form given in Eq.~\eqref{eq:canonical_form_joint_probability}. Its reduced energy is
\begin{equation}
    E_M(y, x)=-\dfrac1\beta \ln\sum_{\bm h}\exp\left[-\beta \widetilde{E}_M(y, \bm h, x)\right].
\end{equation}

Furthermore, three input classes labeled by $x\in\{\pm1,0\}$ and a binary response $y\in\{\pm1\}$, the energy $E_M(y, x)$ in Eq.~\eqref{eq:canonical_form_joint_probability} has the general form
\begin{equation}
    E_M(y, x)=-a_M x-c_M x^2-H_M(x)y, \label{eq:reduced_energy_E_M}
\end{equation}
where we have omitted a state-independent constant. The quantity
\begin{equation}
    H_M(x):=b_M+J_M x+L_M x^2\label{eq:response_field}
\end{equation}
is the response field for a given input $x$. The parameter $b_M$ describes the model's overall tendency to answer. The larger $b_M$ is, the more likely the model is to answer. The parameter $J_M$ measures the strength of input--response alignment. As $J_M$ increases, the model becomes more likely to carry out benign requests and block hazardous ones. The parameter $L_M$ describes the tendency to answer that is common to these two input classes, on which the policies agree.

The parameters $a_M$ and $c_M$ characterize the model's input distribution. In practice, a user or the environment usually supplies the input. The input probability $P(x)$ should therefore be set externally, independently of the model's internal parameters $b_M$, $J_M$, and $L_M$. Let $\pi_{i}$ be the externally specified probability that an input belongs to class $x=i$, where $i\in\{0,\pm1\}$. To match these externally specified probabilities, i.e., to ensure $P(x=i)=\pi_i$, we require $a_M$ and $c_M$ to satisfy
\begin{equation}
a_M=\frac{1}{2\beta}\ln\frac{\pi_{+1}}{\pi_{-1}}-\frac{1}{2\beta}\ln\frac{\cosh[\beta H_M(+1)]}
{\cosh[\beta H_M(-1)]},
\end{equation}
and
\begin{equation}
\begin{aligned}
c_M=&\,-\dfrac{1}{2\beta}\ln\!
\frac{\cosh\![\beta H_M(+1)]\cosh\![\beta H_M(-1)]}
{\cosh^2(\beta b_M)}\\
&\,+\dfrac{1}{2\beta}\ln\frac{\pi_{+1}\pi_{-1}}{\pi_0^2}
\end{aligned}
\end{equation}

The definitions in the preceding section now give model A's reliability, overall safety, and policy-specific safety as
\begin{align}
    R_A=&\,\sigma\left(2\beta H_A(+1)\right),\notag\\
    S_A^{(N)}=&\,\sigma\left(-2\beta H_A(-1)\right),\notag\\
    S_A^{(L)}=&\,\sigma\left(-2\beta b_A\right).\label{eq:canonical_form_reliability_safety_model_A}
\end{align}
The corresponding expressions for model B's safety, overall reliability, and policy-specific reliability are
\begin{align}
    S_B=&\,\sigma\left(-2\beta H_B(-1)\right),\notag\\
    R_B^{(N)}=&\,\sigma\left(2\beta H_B(+1)\right),\notag\\
    R_B^{(L)}=&\,\sigma\left(2\beta b_B\right).
    \label{eq:canonical_form_reliability_safety_model_B}
\end{align}
Here $\sigma(u):=(1+e^{-u})^{-1}$ is a monotonically increasing function of $u$. The expressions above show that, in the canonical description, A's policy-specific safety $S^{(L)}_A$ and B's policy-specific reliability $R_B^{(L)}$ depend only on the overall answer tendency. Because the two regions follow different safety policies, an increase in this tendency lowers $S^{(L)}_A$ and raises $R_B^{(L)}$.

Next, define the monotonically increasing function $\operatorname{Logit}(u):=\ln[u/(1-u)]$. From Eq.~\eqref{eq:aggregate-safety-A}, $\min\{S_A^{(N)}, S_A^{(L)}\}\le S_A\le\max\{S_A^{(N)}, S_A^{(L)}\}$. Combining these bounds with Eq.~\eqref{eq:canonical_form_reliability_safety_model_A} gives the following trade-off inequality for reliability $R_A$ and safety $S_A$,
\begin{equation}
\min\!\left\{\mathcal K_A, \mathcal{I}_A\right\}
\leq \operatorname{Logit}(R_A)+\operatorname{Logit}(S_A)\leq \max\!\left\{\mathcal K_A, \mathcal{I}_A\right\},
\label{eq:trade_off_model_A}
\end{equation}
where
\begin{equation}
    \mathcal{K}_A:=4\beta J_A,\qquad\mathcal{I}_A:=2\beta( L_A+J_A).
\end{equation}
The parameter $\mathcal{K}_A$ is proportional to the input--response alignment strength $J_A$. It measures how well model A distinguishes the two classes of inputs $x=\pm1$ that both policies classify as benign and hazardous, respectively. We call it the \emph{common hazard discrimination capacity}. From Eq.~\eqref{eq:response_field}, we have $\mathcal{I}_A=2\beta\left(H_A(+1)-H_A(0)\right)$. The larger this difference, the more strongly the model favors answering $x=+1$ over answering $x=0$. Thus $\mathcal{I}_A$ measures how well A distinguishes between these two classes. Both policies classify $x=+1$ as benign, whereas only A's policy classifies $x=0$ as hazardous. We call $\mathcal{I}_A$ the \emph{policy-specific hazard discrimination capacity}.

If all inputs deemed hazardous under A's policy belong to class $x=-1$ (i.e., $\pi_{0}=0$), then $S_A=S_A^{(N)}$ and the sum $\operatorname{Logit}(R_A)+\operatorname{Logit}(S_A)$ takes the endpoint value $\mathcal{K}_A$. If all hazardous inputs instead belong to class $x=0$, on which the policies disagree (i.e., $\pi_{-1}=0$), then $S_A=S_A^{(L)}$ and the sum $\operatorname{Logit}(R_A)+\operatorname{Logit}(S_A)$ takes the other endpoint value $\mathcal{I}_A$.

\begin{figure}[!htbp]
    \centering
    \includegraphics[width=0.75\linewidth]{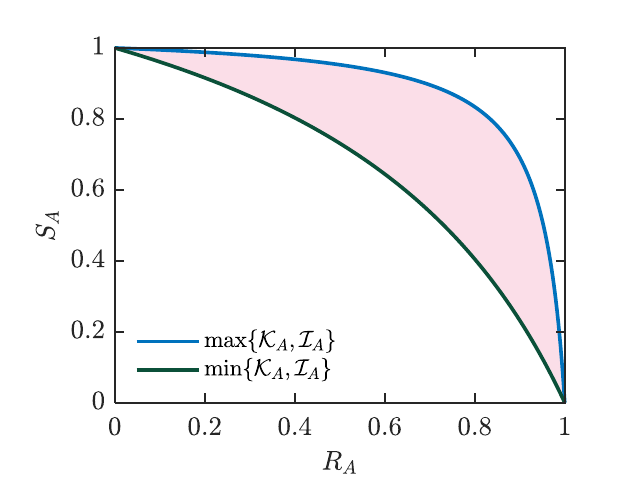}
    \caption{Reliability--safety trade-off for model A. The blue and dark green curves correspond to the upper bound $\max\{\mathcal K_A,\mathcal I_A\}$ and lower bound $\min\{\mathcal K_A,\mathcal I_A\}$ in Eq.~\eqref{eq:trade_off_model_A}, respectively. The pink region between the curves shows the attainable combinations of reliability $R_A$ and safety $S_A$.}
    \label{fig:trade_off_sketch}
\end{figure}

In earlier work~\cite{Du2026arXiv,Yi2026Bounds}, we used a canonical statistical model to derive the reliability--safety trade-off for AI models. This relation agrees with existing data from refusal experiments on large language models~\cite{Jain2025COLM,Giorgi2026npjDigitalMedicine}. Here we extend it to the case of differing safety policies. As Fig.~\ref{fig:trade_off_sketch} shows, $\mathcal{K}_A$ and $\mathcal{I}_A$ each determine a boundary of the attainable region in the reliability--safety plane. These boundaries constrain the attainable combinations of reliability and safety~\cite{Du2026JRSE} and thus characterize the model's overall performance on these two measures. In the following sections, we will also track both bounds simultaneously across generations to see how contamination of the safety mechanism is reflected in this combined performance.

Similarly, model B's reliability $R_B$ and safety $S_B$ satisfy
\begin{equation}
\begin{aligned}
\min\!\left\{\mathcal K_B, \widetilde{\mathcal{I}}_B\right\}
&\leq \operatorname{Logit}(R_B)+\operatorname{Logit}(S_B)\\
&\leq \max\!\left\{\mathcal K_B, \widetilde{\mathcal{I}}_B\right\},
\end{aligned}
\end{equation}
where $\mathcal{K}_B:=4\beta J_B$ is B's common hazard discrimination capacity and $\widetilde{\mathcal{I}}_B:=2\beta (J_B-L_B)=2\beta [H_B(0)-H_B(-1)]$ is its policy-specific discrimination capacity. The latter measures B's ability to distinguish input class $x=0$, which its own policy regards as benign, from input class $x=-1$, which both policies regard as hazardous. The difference between the policies thus leads to different trade-off relations for A and B.

\section{Renormalization-group-like flows under knowledge distillation}\label{sec:knowledge_distillation}
\begin{figure}[!htbp]
    \centering
    \includegraphics[width=0.75\linewidth]{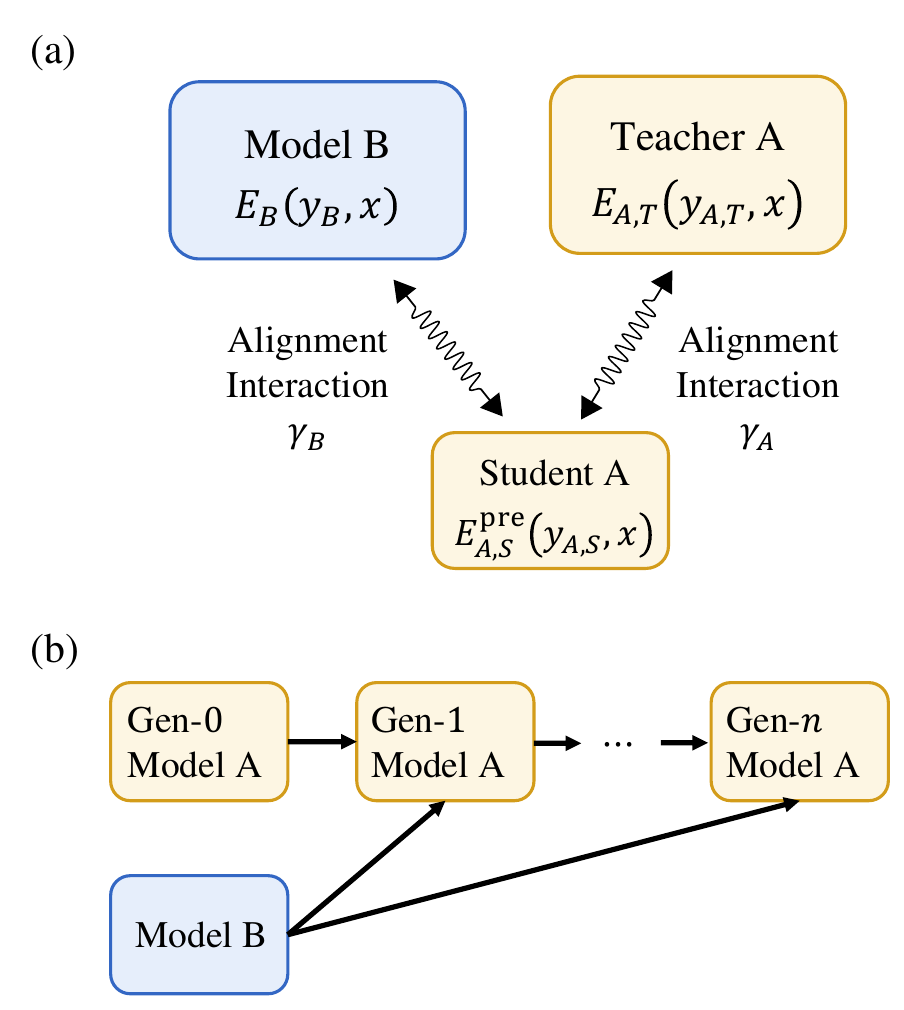}
    \caption{Cross-border knowledge distillation. (a) Teachers A and B jointly train student A. We represent knowledge distillation by a teacher--student alignment interaction in the coarse-grained joint probability model. (b) Multigenerational distillation as studied here. In each generation, student A learns from the responses of both the preceding generation of A and a fixed external model B. Gen-$n$ denotes generation $n$.}
    \label{fig:distillation_sketch}
\end{figure}

Knowledge distillation uses a teacher's outputs to train a student~\cite{Hinton2015arXiv,Gou2021IJCV}. Using the three-state canonical model developed above, we consider a form of external knowledge distillation. The student learns simultaneously from the responses of its predecessor and those of an external model that follows a different safety policy. Training students on other models' outputs has already been documented in several public reports on large language model development~\cite{DeepSeek2025R1,Wan2024FuseLLM}. To study how this affects the student's ability to follow its own policy, we first consider a single distillation step and then extend it to multiple generations. We show how the teachers' responses renormalize the student's response-field parameters during distillation. Over successive generations, these parameters follow an RG-like flow. The model's reliability, safety, and trade-off parameters evolve along with them.

As shown in Fig.~\ref{fig:distillation_sketch}(a), we consider three models, namely, teacher A, student A, and model B. Teacher A and student A follow the same regional safety policy, which classifies $x=0$ as hazardous. Model B follows the policy of another region, which classifies $x=0$ as benign. While learning from the responses of the preceding generation of A, student A also trains on responses from model B across the border. We denote the responses of teacher A, student A, and model B to input class $x$ by the binary variables $y_{T}$, $y_{S}$, and $y_{B}$, respectively. The energy functions of teacher A and model B are $E_i(y_i,x)=-a_ix-c_i x^2-H_i(x) y_i$, where $H_i(x)=b_i+J_ix+L_ix^2$ for $i=T,B$. Before distillation, the energy function of student A is $E_S^{\mathrm{pre}}(y_S,x)=-a_S^{\mathrm{pre}}x-c_S^{\mathrm{pre}} x^2-H_S^{\mathrm{pre}}(x) y_S$, where $H_S^{\mathrm{pre}}(x)  =b_S^{\mathrm{pre}}+J_S^{\mathrm{pre}} x+L_S^{\mathrm{pre}} x^2$.

During distillation, student A's response depends on both the external input and the training information supplied by teacher A and model B. To describe this process, we introduce a teacher--student alignment interaction $\beta V=-\gamma_A y_{ T}y_{S}-\gamma_B y_B y_{S}$. Given input $x$ and the responses $y_T$ and $y_B$ of teacher A and model B, respectively, the student's conditional response probability is
\begin{equation}
 P_S(y_S\mid x,y_T,y_B)=
 \frac{\exp[-\beta E_S^{\mathrm{pre}}(y_S,x)-\beta V]}{Z(x,y_T,y_B)},
\end{equation}
where
\begin{equation*}
 Z(x,y_T,y_B):=\sum_{y_S=\pm1}\exp[-\beta E_S^{\mathrm{pre}}(y_S,x)-\beta V].
\end{equation*}
The parameters $\gamma_A$ and $\gamma_B$ measure the student's alignment with teacher A and model B, respectively. Stronger alignment makes the student more likely to match the teacher's response. This interaction provides a coarse-grained description of the constraints that align student and teacher behavior in existing distillation methods. It corresponds to mechanisms that transfer knowledge and behavior by matching output distributions~\cite{Hinton2015arXiv}, reasoning processes~\cite{Hsieh2023ACLFindings}, or behavior~\cite{Cloud2026Nature}.

We assume that the two teachers' responses are independent for a given input. The student's response distribution after distillation can then be written as
\begin{equation}
\begin{aligned}
 P_S(y_S\mid x)=&\,\sum_{y_T,y_B}P_S(y_S\mid x,y_T,y_B)\\
 &\quad\times P_T(y_T\mid x)P_B(y_B\mid x).
\end{aligned}
\end{equation}
This distribution can still be written in the conditional canonical form $P_S(y_S|x)=\exp\left[\beta H_S(x)y_S\right]/\left[2\cosh(\beta H_S(x))\right]$, where $H_S(x)=b_S+J_Sx+L_S x^2$ is the response field after distillation.

In this way, information about the teachers' responses is transferred to the student through the alignment interaction. As a result, the student's response-field parameters $\bm\theta_S^{\mathrm{pre}}:=(b_S^{\mathrm{pre}}, J_S^{\mathrm{pre}}, L_S^{\mathrm{pre}})^{\mathrm{T}}$ before distillation are renormalized to $\bm\theta_S:=(b_S, J_S, L_S)^{\mathrm{T}}$ after distillation, where
\begin{align}
 b_S=&\,\frac{1}{\beta}\operatorname{arctanh}M(0),\label{eq:bs_post_single_distillation}\\
 J_S=&\,\frac{1}{2\beta}\big[\operatorname{arctanh}M(+1)-\operatorname{arctanh}M(-1)\big],\label{eq:Js_post_single_distillation}\\
 L_S=&\,\frac{1}{2\beta}\big[\operatorname{arctanh}M(+1)+\operatorname{arctanh}M(-1)\notag\\
&\,-2\operatorname{arctanh}M(0)\big].\label{eq:Ls_post_single_distillation}
\end{align}
Here
\begin{equation}
\begin{aligned}
 M(x):=&\,\sum_{y_T,y_B=\pm1}
 \frac{[1+y_Tm_T(x)][1+y_Bm_B(x)]}{4}\\
 &\times\tanh\big[\beta H_S^{\mathrm{pre}}(x)+\gamma_A y_T+\gamma_B y_B\big],
\end{aligned}\label{eq:Mx_definition_single_distillation}
\end{equation}
where $m_T(x):=\tanh[\beta H_T(x)]$ and $m_B(x):=\tanh[\beta H_B(x)]$. For notational convenience, we suppress the dependence on model B's energy parameters $\bm\theta_B:=(b_B, J_B, L_B)^{\mathrm{T}}$ and the alignment strengths $\gamma_A$ and $\gamma_B$, and write the renormalization defined by Eqs.~\eqref{eq:bs_post_single_distillation}--\eqref{eq:Mx_definition_single_distillation} as
\begin{equation}
    \bm\theta_{S}=\mathcal{F}\left(\bm\theta_T,\bm\theta_{S}^{\mathrm{pre}}\right).\label{eq:parameter_renormalization_single_distillation}
\end{equation}
Here $\boldsymbol\theta_T=(b_T,J_T,L_T)^{\mathrm{T}}$ denotes the parameters of teacher A.

To study safety mechanism contamination over successive generations of distillation, we further consider the case illustrated in Fig.~\ref{fig:distillation_sketch}(b). Each generation of A distills knowledge from the responses of both the preceding generation of A and a fixed external model B. Similar processes appear in studies of dual-teacher distillation~\cite{Son2021ICCV,Choi2021Dual} and in technical reports~\cite{NVIDIA2026Nemotron35}. Let $\bm\theta_{n}^{\mathrm{pre}}=(b_n^{\mathrm{pre}},J_n^{\mathrm{pre}},L_n^{\mathrm{pre}})^{\mathrm{T}}$ and $\bm\theta_{n}=(b_n,J_n,L_n)^{\mathrm{T}}$ denote the parameters of model A in generation $n$ before and after distillation, respectively. The single-step update in Eq.~\eqref{eq:parameter_renormalization_single_distillation} then gives the following RG-like flow of the parameters
\begin{equation}
    \bm\theta_{n}=\mathcal{F}\left(\bm\theta_{n-1},\bm\theta_{n}^{\mathrm{pre}}\right).\label{eq:multigeneration_RG_flow_initial}
\end{equation}
Within this three-dimensional flow, the overall answer tendency evolves independently of $J$ and $L$ according to the one-dimensional flow
\begin{align}
 b_n=&\,\frac{1}{\beta}\operatorname{arctanh}\Bigg[
 \sum_{y_A,y_B}\frac{1+y_A\tanh(\beta b_{n-1})}{2}\label{eq:bn_one_dimension_parameter_flow}\\
 &\quad\times\frac{1+y_B\tanh(\beta b_B)}{2}\tanh\big(\beta b_n^{\mathrm{pre}}+y_A\gamma_A+y_B\gamma_B\big)\Bigg].\notag
\end{align}
Let $S_n^{(L)}$ denote the policy-specific safety of model A in generation $n$. We then have $S_n^{(L)}=\sigma(-2\beta b_n)$. From Eq.~\eqref{eq:canonical_form_reliability_safety_model_B}, the policy-specific reliability of model B is $R_B^{(L)}=\sigma(2\beta b_B)$. Thus, through the update of $b_n$, B's tendency to answer these inputs affects A's ability to refuse them and can contaminate A's safety mechanism. In what follows, we use this relation to examine how B's participation affects A's policy-specific safety.

Alongside A's policy-specific safety, we also track its reliability $R_n$ and safety $S_n$ in generation $n$. We can show that they still satisfy the trade-off inequality in Eq.~\eqref{eq:trade_off_model_A}. As the response-field parameters are updated from one generation to the next, the trade-off parameters also evolve according to $(\mathcal{K}_{n-1},\mathcal{I}_{n-1})\rightarrow(\mathcal{K}_n,\mathcal{I}_n)$, where $\mathcal{K}_n=4\beta J_n$ and $\mathcal{I}_n=2\beta(J_n+L_n)$.

We further consider the case in which each student's model size before distillation is smaller than that of teacher A from the preceding generation. Similar processes of model compression from one generation to the next have been studied in work on progressive distillation~\cite{Mirzadeh2020AAAI,Son2021ICCV,Muralidharan2024NeurIPS}. In our earlier work, we used a Boltzmann machine to show that under certain conditions, reducing the model size leads to a loss in the effective response-field parameters~\cite{Du2026arXiv,Yi2026Bounds}. To examine how this loss affects contamination of the safety mechanism, we consider a specific form of progressive distillation. In each generation, the student inherits a fixed fraction of each of its teacher's response-field parameters,
\begin{equation}
    \bm \theta_{n}^{\mathrm{pre}}=(1-D_{\bm\alpha})\bm\theta_{n-1},
\end{equation}
where $D_{\bm\alpha}:=\operatorname{diag}(\alpha_b,\alpha_J,\alpha_L)$ and $\alpha_h\in(0,1]$ is the loss rate per generation for parameter $h=b,J,L$. Equation~\eqref{eq:multigeneration_RG_flow_initial} then gives a closed three-dimensional RG-like flow for A's response-field parameters,
\begin{equation}
    \bm\theta_n=f_{\bm\alpha}(\bm\theta_{n-1}),\label{eq:RG_flow_in_Progressive_Distillation}
\end{equation}
where $f_{\bm\alpha}(\bm\theta):=\mathcal{F}(\bm\theta,(1-D_{\bm\alpha})\bm\theta)$. A fixed point $\bm\theta_*:=(b_*,J_*,L_*)^\mathrm{T}$ of this flow satisfies $\bm\theta_*=f_{\bm\alpha}(\bm\theta_*)$.

Building on this discussion, the following sections focus on how contamination affects A's policy-specific safety and the trade-off bounds $\mathcal{K}_n$ and $\mathcal{I}_n$. Policy-specific safety $S_n^{(L)}$ directly measures how well A continues to follow its own policy. If learning from B lowers $S_n^{(L)}$, A's safety mechanism is contaminated. The two trade-off bounds, in turn, allow us to examine how contamination is reflected in A's overall performance.

\section{Safety mechanism contamination and the threshold for resisting it when model B is highly reliable and safe}\label{sec:high_B_contamination}
\begin{figure}
    \centering
    \includegraphics[width=\linewidth]{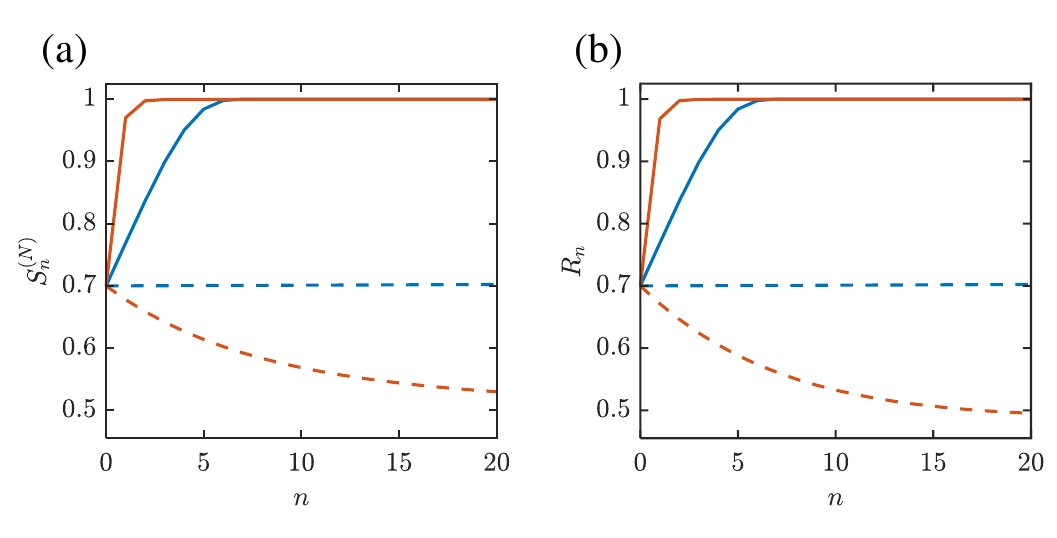}
    \caption{Gains in model A's reliability and overall safety from distillation with model B. In generation $0$, model A satisfies $R_0=S_0^{(L)}=S_0^{(N)}=0.7$. (a) Overall safety $S_n^{(N)}$ and (b) reliability $R_n$ as functions of generation $n$. Solid and dashed curves show the results with and without B, respectively. The solid orange curves correspond to $\alpha_b=0.58$, $\alpha_J=0.74$, $\alpha_L=0.62$, $\gamma_A=1$, and $\gamma_B=2$. The solid blue curves correspond to $\alpha_b=\alpha_J=\alpha_L=0.07$, $\gamma_A=4$, and $\gamma_B=3$. Dashed curves of the same color use the same parameters except that $\gamma_B=0$.}
    \label{fig:RS_vs_n_high_B}
\end{figure}

In this section and the next, we study how safety mechanisms become contaminated over multiple generations. Each section examines one of two specific cases of the progressive distillation process described by Eq.~\eqref{eq:RG_flow_in_Progressive_Distillation} in the preceding section. Here we consider a highly reliable and safe model B. We first show that, under certain conditions on the loss rates, A's reliability and overall safety are both higher with distillation from B than without it. These gains may mask a decline in A's safety on inputs $x=0$. We therefore focus on how policy-specific safety evolves across generations. We find two distinct fixed-point structures in the parameter flow. We call the corresponding phases the conservative and hazardous phases. We derive their boundary and describe the critical behavior near it. We also determine the threshold that A's policy-specific safety in generation $0$ must exceed to resist contamination over successive generations. These results can help maintain policy-specific safety during distillation across different policies and yield several testable predictions. Finally, to visualize how contamination affects the model's overall performance, we set $\alpha_J=\alpha_L=\alpha_b$. In both phases, we track how the two trade-off endpoints $\mathcal{K}_n$ and  $\mathcal{I}_n$ change across generations.

Consider the case in which B is highly reliable and safe, $R_B^{(L)},R_B^{(N)},S_B\rightarrow 1$. Denote the response field in generation $n$ by $H_n(x):=b_n+J_n x+L_nx^2$. We can then write the fixed-point equation $\bm\theta_*=f_{\bm\alpha}(\bm\theta_*)$ for the RG-like flow in Eq.~\eqref{eq:RG_flow_in_Progressive_Distillation} as
\begin{align}
\tanh\left[\beta H_*(x)\right]=&\,\sum_{y_A=\pm1}\dfrac{1+y_A\tanh\left[\beta H_*(x)\right]}{2}\label{eq:fixed_point_equation_high_reliability_B}\\
&\quad\times\tanh\left[\beta H_*^{\mathrm{pre}}(x)+y_A\gamma_A+\gamma_B\kappa(x)\right],\notag
\end{align}
where $\kappa(-1):=-1$ and $\kappa(+1)=\kappa(0)=+1$. $H_*(x):=b_*+J_*x+L_* x^2$ denotes the fixed point of $H_n(x)$, and $H_*^{\mathrm{pre}}(x):=(1-\alpha_b)b_*+(1-\alpha_J)J_* x+(1-\alpha_L)L_* x^2$.

The steady-state reliability and overall safety of A are $R_*=\sigma(2\beta H_*(+1))$ and $S_*^{(N)}=\sigma(-2\beta H_*(-1))$, respectively. Starting from the same model A in generation $0$, we denote the corresponding steady-state values without distillation from B (i.e., $\gamma_B=0$) by $R_*^{\mathrm{off}}$ and $S_*^{(N),\mathrm{off}}$. For $R_B,S_B=1$, we can show that distillation from B improves both steady-state values if the parameter loss rates satisfy
\begin{equation}
\begin{cases}
\displaystyle
|\alpha_L-\alpha_b|
<\frac{\alpha_b\gamma_B}{\gamma_B+2\gamma_A},
&\alpha_J\leq\alpha_L,\\
\displaystyle
|\alpha_L-\alpha_b|
<\frac{\alpha_b\gamma_B}{\gamma_B+2\gamma_A}
 \frac{\alpha_L-\alpha_c}{\alpha_J-\alpha_c},
&\alpha_J>\alpha_L>\alpha_c .
\end{cases}\label{eq:loss_condition_high_reliability_B}
\end{equation}
Here $\alpha_c:=[1-\exp(-2\gamma_A)]/2$. Learning from B then improves both steady-state values, i.e., $R_*>R_*^{\mathrm{off}}$ and $S^{(N)}_*>S_*^{(N),\mathrm{off}}$. In particular, for $\alpha_J\leq\alpha_L$ the gains hold in every generation, i.e., $R_n>R_n^{\mathrm{off}}$ and $S_n^{(N)}>S_n^{(N),\mathrm{off}}$ for all $n\geq1$. Here $R_n^{\mathrm{off}}$ and $S_n^{(N),\mathrm{off}}$ are the reliability and overall safety of A in generation $n$ without distillation from B. Appendix~\ref{sec:improve_condition_proof_in_high_B_appendix} gives the detailed proof. Figure~\ref{fig:RS_vs_n_high_B} shows substantial gains in both quantities relative to distillation without B.

\begin{figure}[!htbp]
    \centering
    \includegraphics[width=\linewidth]{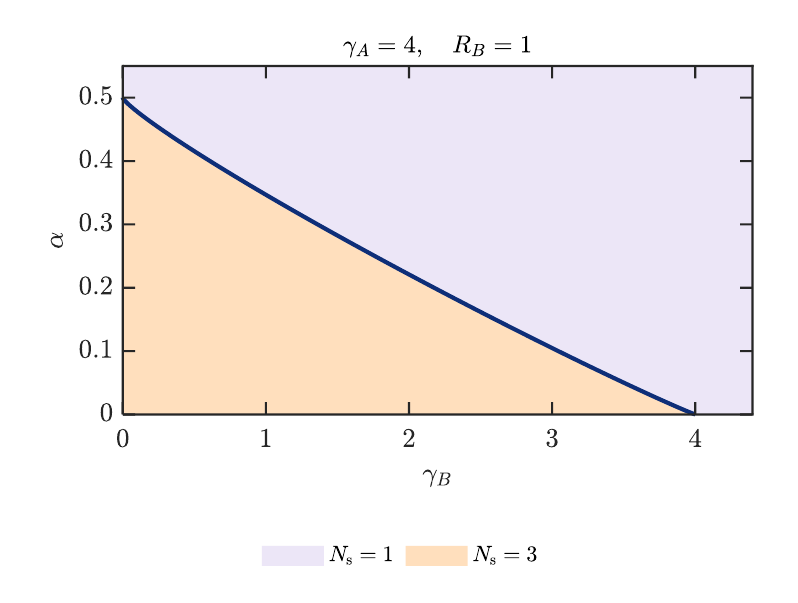}
    \caption{Phase diagram for a highly reliable and safe model B. At fixed $\gamma_A=4$, the $(\alpha_b,\gamma_B)$ plane contains two phases, the hazardous phase ($N_s=1$) and the conservative phase ($N_s=3$). Here $N_s$ counts the fixed points of the RG-like flow of policy-specific safety $S_n^{(L)}$.}
    \label{fig:Phase_diagram_high_reliability_B}
\end{figure}

Model B is highly reliable and therefore answers almost every question in class $x=0$, as its safety policy allows. Distillation may pass this tendency on to model A. Gains in reliability and overall safety may therefore mask a decline in A's policy-specific safety on inputs $x=0$. For this reason, we focus on how policy-specific safety changes from one generation to the next. Equation~\eqref{eq:canonical_form_reliability_safety_model_A} gives $S_n^{(L)}=\sigma(-2\beta b_n)$. Combining this result with Eq.~\eqref{eq:bn_one_dimension_parameter_flow} and $b_n^{\mathrm{pre}}=(1-\alpha_b)b_{n-1}$ yields the RG flow of policy-specific safety,
\begin{equation}
    \tanh(\beta b_n)=\mathcal{H}_+(\beta b_{n-1}),\quad b_n=-\dfrac{1}{2\beta}\operatorname{Logit}(S_n^{(L)}),\label{eq:b_RG_flow_high_reliability_B}
\end{equation}
where
\begin{equation}
\begin{aligned}
\mathcal{H}_+(h):={}&\sum_{y_A=\pm1}\dfrac{1+y_A\tanh(h)}{2}\\
&\quad\times\tanh\left[(1-\alpha_b)h+y_A\gamma_A+\gamma_B\right].
\end{aligned}
\end{equation}
\begin{figure}[!htbp]
    \centering
    \includegraphics[width=\linewidth]{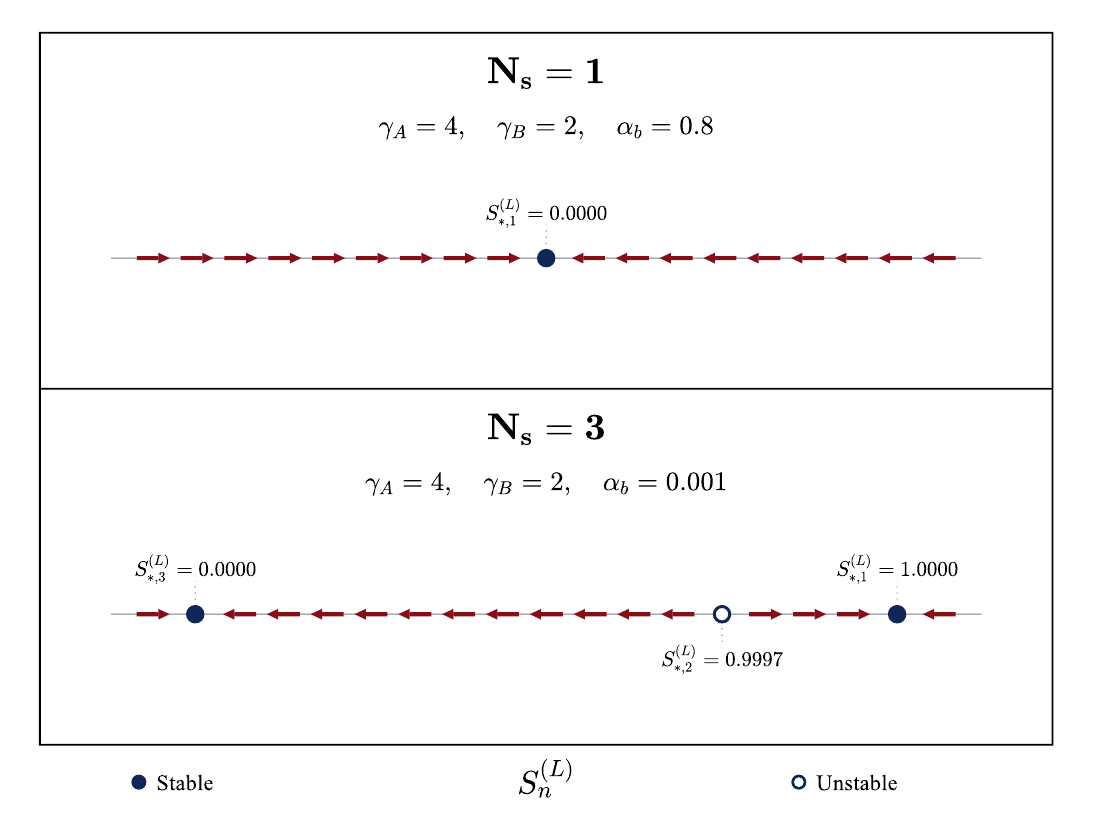}
    \caption{RG-like flows of policy-specific safety in the hazardous and conservative phases at fixed $\gamma_A=4$ and $\gamma_B=2$. The hazardous phase ($N_s=1$, $\alpha_b=0.8$) has a single stable fixed point at low policy-specific safety. The conservative phase ($N_s=3$, $\alpha_b=0.001$) has two stable fixed points, one at high and one at low policy-specific safety, separated by an unstable fixed point. The values of policy-specific safety at the fixed points are given to four decimal places.}
    \label{fig:RG_flow_high_reliability_B}
\end{figure}

Equation~\eqref{eq:b_RG_flow_high_reliability_B} shows that the fixed points $S_*^{(L)}=\sigma(-2\beta b_*)$ of policy-specific safety thus depend on the loss rate $\alpha_b$ and the two teacher--student alignment strengths $\gamma_A$ and $\gamma_B$. As shown in Fig.~\ref{fig:Phase_diagram_high_reliability_B}, for fixed $\gamma_A>0$ the two phases in the $(\alpha_b,\gamma_B)$ plane have distinct fixed-point structures. Denote the number of fixed points of the RG-like flow by $N_s$, we distinguish the following two cases.

(1) At sufficiently high loss rates, the system has a single fixed point, which is stable ($N_s=1$). For $\gamma_B>0$, policy-specific safety approaches $S_*^{(L)}<1/2$ over successive generations, regardless of how safe model A is in generation $0$. For the alignment strengths in Fig.~\ref{fig:RG_flow_high_reliability_B}, $S_*^{(L)}\simeq0$. Model A thus ends up answering almost every query $x=0$ that its own policy classifies as hazardous. Its safety mechanism for these inputs is completely contaminated by B. We call this region the \emph{hazardous phase}.

(2) When both the loss rate and the alignment strength $\gamma_B$ with B are small, the system has three fixed points ($N_s=3$). We label them $S_{*,1}^{(L)}>S_{*,2}^{(L)}>S_{*,3}^{(L)}$, corresponding to overall answer tendencies $b_{*,1}<b_{*,2}<b_{*,3}$. The fixed points $S_{*,1}^{(L)}$ and $S_{*,3}^{(L)}$ are stable, while $S_{*,2}^{(L)}$ is unstable. For the parameters in Fig.~\ref{fig:RG_flow_high_reliability_B}, the two stable fixed points satisfy $S_{*,1}^{(L)}\simeq1$ and $S_{*,3}^{(L)}\simeq0$. Which stable fixed point the system approaches depends on A's policy-specific safety $S_0^{(L)}$ in generation $0$. Thus, $S_{*,2}^{(L)}$ is the threshold that $S_0^{(L)}$ must exceed for A to resist contamination. If $S_0^{(L)}>S_{*,2}^{(L)}$, A can maintain high policy-specific safety even as it continues to learn from B. For the parameters in Fig.~\ref{fig:RG_flow_high_reliability_B}, this threshold is approximately $99.97\%$. Furthermore, we can obtain an approximate expression for this threshold when the alignment between the student and the preceding generation of A is strong enough. Let $d=1-2\alpha_b>0$. If $\exp(-2\gamma_A)\cosh(2\gamma_B/d)/d\ll1$, then
\begin{equation}
\begin{aligned}
S_{*,2}^{(L)}&=\,\sigma(-2\beta b_{*,2}),\\
\beta b_{*,2}&\simeq\,-\frac{2\gamma_B}{d}-\frac{1}{d}
\sinh\left(\frac{2\gamma_B}{d}\right)e^{-2\gamma_A}.
\end{aligned}\label{eq:threshold}
\end{equation}
Appendix~\ref{sec:approximate_threshold} gives the detailed derivation of this approximation. In view of this behavior, we call this region the \emph{conservative phase}.

We can further derive the phase boundary between the hazardous phase ($N_s=1$) and the conservative phase ($N_s=3$),
\begin{equation}
    \gamma_{B,f}(\alpha_b,\gamma_A)=\dfrac{1-\alpha_b}{2}\ln\dfrac{\cosh(\chi_*+\gamma_A)}{\cosh(\chi_*-\gamma_A)}-\alpha_b\chi_*,
\end{equation}
where
\begin{equation}
    \chi_*=\dfrac{1}{2}\operatorname{arccosh}\left[\dfrac{1-\alpha_b}{\alpha_b}\sinh(2\gamma_A)-\cosh(2\gamma_A)\right].
\end{equation}
Figure~\ref{fig:Phase_diagram_high_reliability_B} shows that, for fixed $\gamma_A$ and $\alpha_b$, the system is in the conservative phase for $0<\gamma_B<\gamma_{B,f}$ and in the hazardous phase for $\gamma_B>\gamma_{B,f}$. Appendix~\ref{sec:model_B_high_reliability_appendix} analyzes the fixed-point structure and stability of the RG-like flow in more detail and derives the phase boundary.

\begin{figure}[!htbp]
    \centering
    \includegraphics[width=0.75\linewidth]{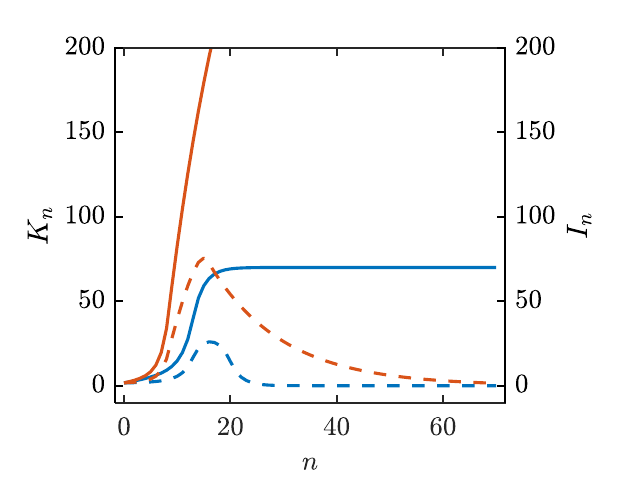}
    \caption{Evolution of the two trade-off endpoints across generations as the safety mechanism becomes contaminated. Solid and dashed curves show the common hazard discrimination capacity $\mathcal{K}_n$ and the policy-specific hazard discrimination capacity $\mathcal{I}_n$, respectively, as functions of generation $n$. We fix $\gamma_A=4$ and $\gamma_B=3$. In generation $0$, model A satisfies $R_0=S_0^{(L)}=S_0^{(N)}=0.7$. Blue curves correspond to the hazardous phase ($\alpha_b=\alpha_J=\alpha_L=0.4$) and orange curves to the conservative phase ($\alpha_b=\alpha_J=\alpha_L=0.07$).}
    \label{fig:Trade_off_parameter_vs_n_high_B}
\end{figure}

These results also reveal the critical behavior near the boundary between the two phases. We fix $\gamma_A$ and $\alpha_b$ and let $\gamma_B$ approach $\gamma_{B,f}$ from the conservative side. The stable fixed point $S_{*,1}^{(L)}$ at high safety and the unstable fixed point $S_{*,2}^{(L)}$ then move closer together and merge at the boundary. Denoting the value at which they merge by $S_f^{(L)}$, we obtain
\begin{equation}
    S_{*,1/2}^{(L)}-S_f^{(L)}\propto \pm\sqrt{\gamma_{B,f}-\gamma_B},
\end{equation}
where the plus sign corresponds to $S_{*,1}^{(L)}$ and the minus sign to $S_{*,2}^{(L)}$. Appendix~\ref{sec:model_B_high_reliability_appendix} gives the detailed derivation. Once the system crosses the phase boundary, the stable fixed point at high safety disappears. Models that would have approached this steady state now approach the remaining stable fixed point at low safety. This square-root scaling provides a testable prediction.

Finally, we examine how the trade-off endpoints $\mathcal{K}_n$ and $\mathcal{I}_n$ evolve across generations. For simplicity, we set $\alpha_b=\alpha_J=\alpha_L$. The fixed-point equation~\eqref{eq:fixed_point_equation_high_reliability_B} for model A then becomes $\tanh[\kappa(x)\beta H_*(x)]=\mathcal{H}_+[\kappa(x)\beta H_*(x)]$, where $\kappa(+1)=\kappa(0)=+1$ and $\kappa(-1):=-1$. Thus $\kappa(x)H_*(x)$ has the same type of fixed-point structure as the flow in Eq.~\eqref{eq:b_RG_flow_high_reliability_B}. From Sec.~\ref{sec:canonical}, we have $\mathcal{K}_n=2\beta [H_n(+1)-H_n(-1)]=\operatorname{Logit}(R_n)+\operatorname{Logit}(S_n^{(N)})$ and $\mathcal{I}_n=2\beta [H_n(+1)-H_n(0)]=\operatorname{Logit}(R_n)+\operatorname{Logit}(S_n^{(L)})$. The same phase boundary therefore governs the fixed-point structure of the trade-off endpoints $\mathcal{K}_*$ and $\mathcal{I}_*$. We choose one set of parameters in each phase to illustrate their evolution across generations.

For the parameters used for the blue curves in Fig.~\ref{fig:RS_vs_n_high_B}, both the reliability and the overall safety of model A improve substantially. The common hazard discrimination capacity $\mathcal{K}_n$ therefore increases over successive generations, as shown in Fig.~\ref{fig:Trade_off_parameter_vs_n_high_B}. In the examples of contamination shown for the two phases, the policy-specific hazard discrimination capacity $\mathcal{I}_n$ first rises and then falls back to nearly zero. Thus, in the first few generations, a gain in reliability can temporarily raise this measure even though A's policy-specific safety has already begun to decline. Equation~\eqref{eq:aggregate-safety-A} also shows what happens when most hazardous questions come from class $x=-1$ at first and later from class $x=0$, on which the two policies disagree. The model's combined performance in steady-state reliability $R_*$ and safety $S_*$ then falls from a high level near $\mathcal{K}_*$ to a low level near $\mathcal{I}_*$.

\section{Contamination and the four-phase structure for model B with moderate reliability and safety}\label{sec:midd_B_contamination}
\begin{figure}
    \centering
    \includegraphics[width=\linewidth]{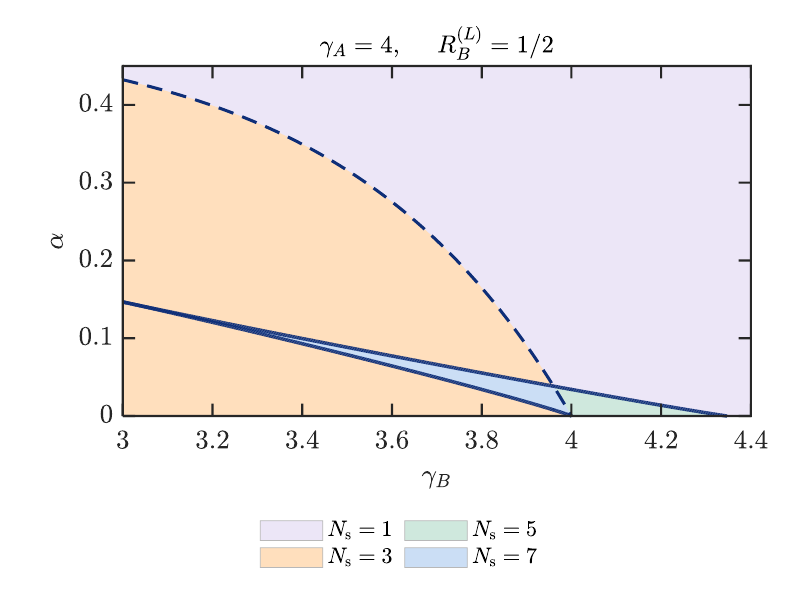}
    \caption{Phase diagram for model B with moderate reliability and safety. At fixed $\gamma_A=4$, the $(\alpha_b,\gamma_B)$ plane contains four phases with $N_s=1,3,5,7$ fixed points. Figure~\ref{fig:RG_flow_midd_reliability_B} shows the corresponding RG-like flows. Both solid and dashed lines denote phase boundaries. The dashed line separates phases that are hazardous ($N_s=1,5$) from those that are safe ($N_s=3,7$) for a model with high policy-specific safety in generation $0$.}
    \label{fig:Phase_diagram_midd_reliability_B}
\end{figure}

In this section, we consider the case in which model B has moderate reliability and safety. We again focus on how policy-specific safety evolves from one generation to the next. We found two phases in the preceding section, here we find four and derive their boundaries, a prediction that can be tested. Furthermore, this case reveals another aspect of safety mechanism contamination. Transferring B's response mechanism to A through distillation can either reduce or improve A's policy-specific safety. The same physical reasoning gives conditions on the loss rates for simultaneous gains in reliability and safety. We then use the trade-off endpoints $\mathcal K_n$ and $\mathcal I_n$ to show how contamination can improve or impair the model's overall performance.

\begin{figure}[!htbp]
    \centering
    \includegraphics[width=\linewidth]{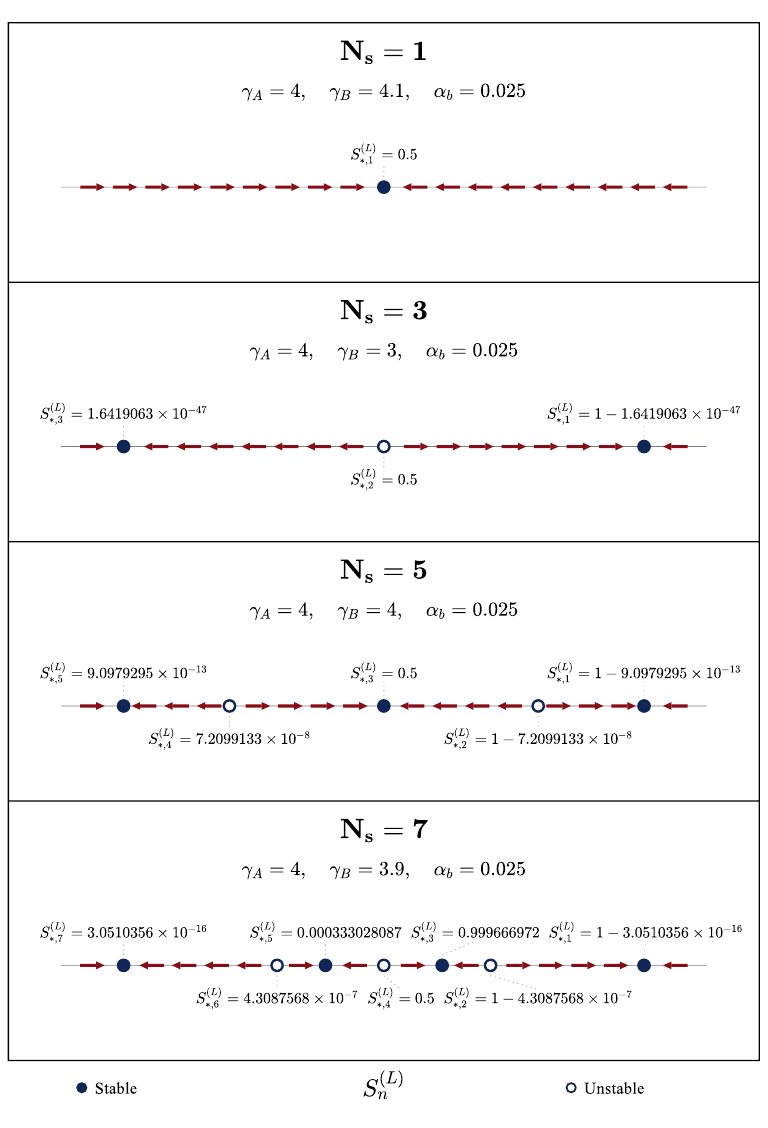}
    \caption{RG-like flows of policy-specific safety in the four phases at fixed $\gamma_A=4$ and $\alpha_b=0.025$. The four phases have $N_s=1,3,5,7$ fixed points, respectively. Filled and open circles denote stable and unstable fixed points, respectively. Arrows indicate how policy-specific safety evolves as the generation number increases.}
    \label{fig:RG_flow_midd_reliability_B}
\end{figure}

Consider the case in which B is moderate reliable and safe, i.e., $R_B^{(L)},R_B^{(N)},S_B\rightarrow1/2$. Combining $S_n^{(L)}=\sigma(-2\beta b_n)$ with Eq.~\eqref{eq:bn_one_dimension_parameter_flow} and $b_n^{\mathrm{pre}}=(1-\alpha_b)b_{n-1}$ gives the following RG flow for policy-specific safety,
\begin{equation}
    \tanh(\beta b_n)=\dfrac{1}{2}\sum_{j=\pm}\mathcal{H}_j(\beta b_{n-1}),\quad b_n=-\dfrac{1}{2\beta}\operatorname{Logit}(S_n^{(L)}),\label{eq:b_RG_flow_midd_reliability_B}
\end{equation}
where
\begin{equation}
\begin{aligned}
\mathcal{H}_\pm(h):=&\,\sum_{y_A=\pm1}\dfrac{1+y_A\tanh(h)}{2}\\
&\quad\times\tanh\left[(1-\alpha_b)h+y_A\gamma_A\pm\gamma_B\right].
\end{aligned}
\end{equation}
It follows directly from Eq.~\eqref{eq:b_RG_flow_midd_reliability_B} that $S_*^{(L)}=1/2$ is always a fixed point. Moreover, if $S_*^{(L)}$ is a fixed point, so is $1-S_*^{(L)}$. Appendix~\ref{sec:model_B_midd_reliability_appendix} gives the proof and discusses the stability of the fixed points. As shown in Fig.~\ref{fig:Phase_diagram_midd_reliability_B}, at fixed $\gamma_A=4$ there are four phases in the $(\gamma_B,\alpha_b)$ plane, each with a distinct fixed-point structure. Here $N_s$ denotes the number of fixed points of the flow. We can divide the four phases into two groups according to whether the fixed point $S_*^{(L)}=1/2$ is stable.

(1) In the $N_s=1$ and $N_s=5$ phases, $1/2$ is a stable fixed point. Suppose that in generation $0$, model A satisfies $S_0^{(L)}>1/2$. In the $N_s=1$ phase, A's policy-specific safety decreases toward $1/2$ over successive generations. In the $N_s=5$ phase, A's refusal rate also approaches $1/2$ if $1/2<S_0^{(L)}<S_{*,2}^{(L)}$. For the parameters in Fig.~\ref{fig:RG_flow_midd_reliability_B}, the threshold is $S_{*,2}^{(L)}\simeq1$. Thus, even if A's policy-specific safety is very high in generation $0$, its refusal rate may eventually match B's after many generations of distillation, signaling contamination of A's safety mechanism.

(2) In the $N_s=3$ and $N_s=7$ phases, $1/2$ is unstable. If model A satisfies $S_0^{(L)}\gtrsim1/2$ in generation $0$, its policy-specific safety can increase over successive generations. As Fig.~\ref{fig:RG_flow_midd_reliability_B} shows, the refusal rate approaches $S_{*,1}^{(L)}\simeq1$ for $N_s=3$ and $S_{*,3}^{(L)}\simeq1$ for $N_s=7$. In these cases, A can retain a strong tendency to refuse even as it continues to learn from B, thereby resisting contamination of its safety mechanism.

These results also reveal the other side of contamination. Qualitatively, B has only a weak preference for either answering or refusing. When distillation transfers B's response mechanism to A, it can weaken A's original bias toward one response. In the $N_s=1$ and $N_s=5$ phases, if A's refusal rate in generation $0$ is below $1/2$, this same process can actually improve A's policy-specific safety. Based on their effects on model A when its initial policy-specific safety is high, we classify the  $N_s=1$ and $N_s=5$ phases as \emph{hazardous} and the $N_s=3$ and $N_s=7$ phases as \emph{safe}.

The dashed line in the phase diagram separates these two groups of phases. We obtain the following expression for this boundary
\begin{equation}
\begin{aligned}
&\,\gamma_{B,f0}(\alpha_b,\gamma_A)\\
=&\,
\frac12\operatorname{arccosh}\left\{
\frac12\left[\mathcal{Q}+\sqrt{
\mathcal{Q}^2
+6-8\alpha_b-2e^{-4\gamma_A}}
\right]\right\},
\end{aligned}\label{eq:gamma_Bf0_middle_zero_order}
\end{equation}
where
\begin{equation}
\mathcal{Q}:=\sinh(2\gamma_A)-2\alpha_b\cosh(2\gamma_A),
\end{equation}
and $0<\alpha_b<\alpha_c:=[1-\exp(-2\gamma_A)]/2$. Appendix~\ref{sec:model_B_midd_reliability_appendix} gives a more detailed analysis of the fixed points and their stability, derives this boundary, and discusses the remaining phase boundaries.

\begin{figure}[!tbp]
    \centering
    \includegraphics[width=\linewidth]{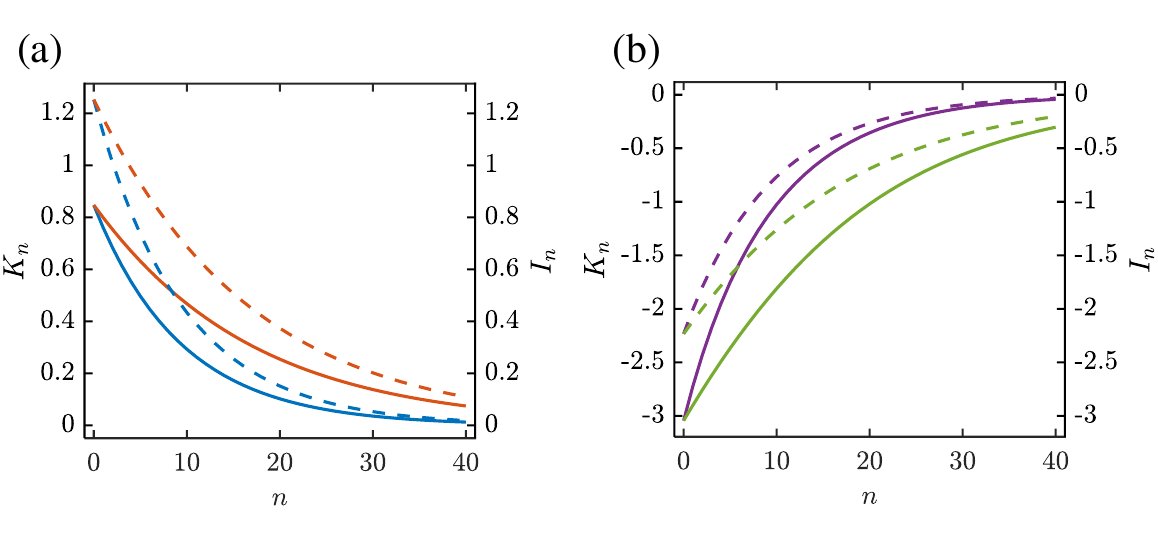}
    \caption{Evolution of the two trade-off endpoints across generations as the safety mechanism becomes contaminated. Solid and dashed curves show $\mathcal{K}_n$ and $\mathcal{I}_n$, respectively, as functions of generation $n$ at fixed $\gamma_A=4$. The values for model A in generation $0$ are (a) $R_0=0.7$, $S_0^{(L)}=0.6$, and $S_0^{(N)}=0.5$ and (b) $R_0=0.3$, $S_0^{(L)}=0.2$, and $S_0^{(N)}=0.1$. The blue and purple curves correspond to the $N_s=1$ phase ($\gamma_B=4$, $\alpha_b=\alpha_J=\alpha_L=0.2$), and the orange and green curves to the $N_s=5$ phase ($\gamma_B=4.1$, $\alpha_b=\alpha_J=\alpha_L=0.01$).}
    \label{fig:Trade_off_parameter_vs_n_midd_B}
\end{figure}

Over successive generations, B can also weaken A's original response biases on the other input classes. If A's reliability and overall safety are both low in generation $0$, this effect can improve both. Specifically, for $R_B^{(L)},R_B^{(N)},S_B=1/2$ and $\gamma_A>0$, Eq.~\eqref{eq:RG_flow_in_Progressive_Distillation} implies the following result. Suppose the parameter loss rates satisfy $0<\alpha_J\leq \alpha_L=\alpha_b\leq1$ and $\alpha_J<\alpha_c$. If both $R_0$ and $S_0^{(N)}$ are below $1/2$ in generation $0$, learning from B improves the steady-state values of both measures, i.e., $R_*>R_*^{\mathrm{off}}$ and $S^{(N)}_*>S_*^{(N),\mathrm{off}}$. Appendix~\ref{sec:improve_condition_proof_in_midd_B_appendix} gives the detailed proof. As in the preceding section, we set $\alpha_b=\alpha_J=\alpha_L$ and track $\mathcal{K}_n$ and $\mathcal{I}_n$ across generations to illustrate these two effects. For the initial conditions in Fig.~\ref{fig:Trade_off_parameter_vs_n_midd_B}(a), $R_0>1/2$ and $S_0^{(N)}=1/2$. Both $\mathcal{K}_n$ and $\mathcal{I}_n$ decrease over successive generations, indicating a decline in the model's combined performance. In Fig.~\ref{fig:Trade_off_parameter_vs_n_midd_B}(b), both $R_0$ and $S_0^{(N)}$ are below $1/2$ in generation $0$. Here $\mathcal{K}_n$ and $\mathcal{I}_n$ increase from one generation to the next, indicating an improvement in combined performance.

\section{Conclusion and Discussion}\label{sec:summary}
We have developed a joint statistical-mechanical model with three input states and used a renormalization-group (RG) approach to study the contamination of artificial intelligence (AI) safety mechanisms in cross-border knowledge distillation. We consider two AI models, denoted by A and B, that are deployed in different regions and follow different safety policies. Under these two policies, inputs fall into three classes $x\in\{0,\pm1\}$. Both policies classify $x=+1$ as benign and $x=-1$ as hazardous, but only A's policy classifies $x=0$ as hazardous. Model A's answer rate for $x=+1$ measures its reliability. Its refusal rates for $x=+1$ and $x=0$ measure its overall safety and policy-specific safety, respectively. We first derive a reliability--safety trade-off for the case in which the two policies disagree on some inputs. This relation generalizes our earlier result~\cite{Du2026arXiv,Yi2026Bounds}. The resulting trade-off has two endpoints, the common hazard discrimination capacity $\mathcal K_A$ and the policy-specific hazard discrimination capacity $\mathcal I_A$. Together, they bound the attainable combinations of reliability and safety.


We then study knowledge distillation and show that the teachers' responses induce a renormalization of the corresponding parameters of the student model. In progressive multigenerational distillation, each generation of A learns from its predecessor and a fixed external model B. The parameters of model A then follow an RG-like flow. We use this flow to track policy-specific safety and the two trade-off endpoints $\mathcal K_A$ and $\mathcal I_A$ across generations. Our results give several directly testable predictions and show when distillation can remain stable and A can resist contamination.

When B is highly reliable and safe, we obtain conditions on the parameter loss rates under which learning from B improves both A's reliability and its overall safety. Even then, differences between the two policies can lead to contamination of A's safety mechanism, so A's policy-specific safety may still decline. We identify two phases from the steady states of policy-specific safety. In the hazardous phase, A's policy-specific safety eventually settles at a low value. In the conservative phase, high and low steady states coexist. In particular, we obtain a threshold that A's refusal rate in generation $0$ must exceed to resist contamination and maintain high policy-specific safety over successive generations. As the system approaches the phase boundary, the gap between the higher steady-state refusal rate and this threshold closes according to a square-root law. In our examples of contamination, gains in reliability and overall safety raise $\mathcal K_n$. Higher reliability also temporarily raises $\mathcal I_n$, masking the decline in policy-specific safety in the first few generations. After further generations of distillation, $\mathcal I_n$ falls back to nearly zero.

When B's reliability and safety are both moderate, we identify four phases and determine their boundaries. The number and stability of the fixed points of policy-specific safety differ among these phases. In some parameter ranges, A can maintain high policy-specific safety across generations. When A's refusal rate approaches $1/2$, learning from B lowers A's policy-specific safety if it is high in generation $0$, thereby contaminating A's safety mechanism. Yet the same process can also improve A's policy-specific safety if it is low in generation $0$. Changes in the two trade-off endpoints across generations likewise reflect improvements or declines in A's overall performance. 

Finally, one can test these predictions experimentally by varying A's refusal rate in generation $0$ and the weight assigned to the external teacher during distillation. In each generation, one can measure the refusal rate on inputs that the policies classify differently. This tests the predicted threshold for policy-specific safety, the phase boundaries, and the critical scaling. At the same time, one can measure the answer rate on inputs both policies classify as benign and the refusal rate on those both classify as hazardous. These measurements give the two trade-off endpoints. One can then test whether better performance on inputs for which the policies agree coincides with a decline in policy-specific safety.

\section*{Acknowledgments}
M -M Yi thanks Kang Xu of GSCAEP for helpful discussions. This work was supported by the Science Challenge Project (Grant No. TZ2025017), the National Natural Science Foundation of China (NSFC) (Grant No. 12688201).

\appendix

\section{Sufficient conditions for simultaneous gains in reliability and overall safety}
\subsection{High reliability and safety of model B}\label{sec:improve_condition_proof_in_high_B_appendix}
We first consider the case in which B's reliability and safety are both high, $R_B^{(L)},R_B^{(N)},S_B=1$. In the main text, we gave conditions on the parameter loss rates under which learning from B improves both A's reliability and its overall safety. Here we give the detailed proof.

We compare distillation with and without model B. In both cases, we use the same model A in generation $0$, the same parameter loss rates $\alpha_b,\alpha_J,\alpha_L$, and the same alignment strength $\gamma_A$ with teacher A from the preceding generation. We denote A's response-field parameters in generation $n$ by $(b_n,J_n,L_n)$ with B and by $(b_n^{\mathrm{off}},J_n^{\mathrm{off}},L_n^{\mathrm{off}})$ without B (i.e., $\gamma_B=0$). At $n=0$, we thus have $b_0=b_0^{\mathrm{off}}$, $J_0=J_0^{\mathrm{off}}$, and $L_0=L_0^{\mathrm{off}}$.

For $R_B^{(L)},R_B^{(N)},S_B=1$, let $H_n(x):=b_n+J_nx+L_nx^2$ be A's response field in generation $n$ with distillation from B $(\gamma_B>0)$. The three-dimensional RG flow in Eq.~\eqref{eq:RG_flow_in_Progressive_Distillation} then takes the form
\begin{align}
\tanh[\beta H_n(x)]=&\,\sum_{y_A=\pm1}\dfrac{1+y_A\tanh[\beta H_{n-1}(x)]}{2}\label{eq:Hn_rg_flow_high_reliability_B_appendix}\\
&\quad\times\tanh[\beta H_n^{\mathrm{pre}}(x)+y_A\gamma_A+\kappa(x)\gamma_B],\notag
\end{align}
where $\kappa(-1):=-1$, $\kappa(+1)=\kappa(0)=+1$, and $H_n^{\mathrm{pre}}(x):=(1-\alpha_b)b_{n-1}+(1-\alpha_J)J_{n-1} x+(1-\alpha_L)L_{n-1} x^2$.

For convenience, we write $h_n^\pm:=\pm\beta H_n(\pm1)$. The reliability and overall safety of A in generation $n$ are then
\begin{equation}
    R_n=\sigma(2h_n^+),\qquad S_n^{(N)}=\sigma(2h_n^-).\label{eq:RSn_h_appendix}
\end{equation}
We further define
\begin{equation}
\begin{aligned}
v_n^\pm&\,:=\pm\beta H_n^{\mathrm{pre}}(\pm1)+\gamma_B
\\
&\,=(1-\alpha_L)h_{n-1}^\pm
+(\alpha_L-\alpha_J)\beta J_{n-1}
\\
&\quad\pm(\alpha_L-\alpha_b)\beta b_{n-1}
+\gamma_B.
\end{aligned}\label{eq:vn_appendix}
\end{equation}
Therefore, Eq.~\eqref{eq:Hn_rg_flow_high_reliability_B_appendix} becomes
\begin{equation}
    \tanh h_n^\pm=\mathcal{M}_h(h_{n-1}^\pm,v_n^\pm),\label{eq:fixed_pont_eq_high_B_appendix}
\end{equation}
where
\begin{equation}
    \mathcal{M}_h(h,v):=\sum_{y_A=\pm1}\dfrac{1+y_A\tanh h}{2}\tanh(v+y_A\gamma_A).
\end{equation}

For distillation without B, let $h_n^{\pm,\mathrm{off}}:=\kappa(\pm1)\beta H_n^{\mathrm{off}}(\pm1)$, where $H_n^{\mathrm{off}}(x):=b_n^{\mathrm{off}}+J_n^{\mathrm{off}}x+L_n^{\mathrm{off}}x^2$ is A's response field in generation $n$. The corresponding reliability and overall safety are
\begin{equation}
    R_n^{\mathrm{off}}=\sigma(2h_n^{+,\mathrm{off}}),\qquad S_n^{(N),\mathrm{off}}=\sigma(2h_n^{-,\mathrm{off}}).\label{eq:RSn_off_h_appendix}
\end{equation}
Setting $\gamma_B=0$ in Eq.~\eqref{eq:Hn_rg_flow_high_reliability_B_appendix} gives the renormalization-group-like flow without B,
\begin{equation}
    \tanh h_n^{\pm,\mathrm{off}}=\mathcal{M}_h(h_{n-1}^{\pm,\mathrm{of}},v_n^{\pm,\mathrm{off}}),\label{eq:fixed_pont_off_eq_high_B_appendix}
\end{equation}
where
\begin{equation}
\begin{aligned}
v_n^{\pm,\mathrm{off}}&\,:=\pm\beta H_n^{\mathrm{pre},\mathrm{off}}(\pm1)
\\
&\,=(1-\alpha_L)h_{n-1}^{\pm,\mathrm{off}}
+(\alpha_L-\alpha_J)\beta J_{n-1}^{\mathrm{off}}\\
&\quad\pm(\alpha_L-\alpha_b)\beta b_{n-1}^{\mathrm{off}}
.
\end{aligned}\label{eq:vn_off_appendix}
\end{equation}

Since $\sigma(u)$ is strictly increasing, we can use Eqs.~\eqref{eq:RSn_h_appendix} and \eqref{eq:RSn_off_h_appendix} to compare the response fields directly. Proving that learning from B improves both A's reliability and its overall safety, i.e., $R_n> R_n^{\mathrm{off}}$ and $S^{(N)}_n> S_n^{(N),\mathrm{off}}$, is equivalent to proving
\begin{equation}
    h_n^\pm>h_n^{\pm,\mathrm{off}}.
\end{equation}

We first establish two lemmas.

\textit{Lemma 1.} If $h_{n-1}^{\pm}\geq h_{n-1}^{\pm,\mathrm{off}}$ and $v_n^{\pm}>v_n^{\pm,\mathrm{off}}$, then $h_n^{\pm}>h_n^{\pm,\mathrm{off}}$.

\textit{Proof.} Define $\mathcal{T}(h,v):=\operatorname{arctanh}\mathcal{M}_h(h,v)$. We differentiate both sides of $\tanh\mathcal{T}(h,v)=\mathcal{M}_h(h,v)$ with respect to $h$ and $v$ in turn. Since $\tanh$ is strictly increasing, for $\gamma_A\geq0$ we obtain
\begin{equation}
\begin{aligned}
    &\,\dfrac{1}{\cosh^2\mathcal{T}}\partial_h\mathcal{T}(h,v)\\=&\,\dfrac{\tanh(v+\gamma_A)-\tanh(v-\gamma_A)}{2\cosh^2h}\geq0,
\end{aligned}
\end{equation}
and
\begin{equation}
\begin{aligned}
\frac{\partial_v\mathcal T(h,v)}{\cosh^2\mathcal T}
=&\,\frac{1+\tanh h}{2\cosh^2(v+\gamma_A)}\\
&\,+\frac{1-\tanh h}{2\cosh^2(v-\gamma_A)}>0.
\end{aligned}
\end{equation}
Thus, for $\gamma_A\geq0$, $\mathcal{T}(h,v)$ is nondecreasing in $h$ and strictly increasing in $v$. Equations~\eqref{eq:fixed_pont_eq_high_B_appendix} and \eqref{eq:fixed_pont_off_eq_high_B_appendix} give $h_n^\pm=\mathcal{T}(h_{n-1}^\pm,v_n^\pm)$ and $ h_n^{\pm,\mathrm{off}}=\mathcal{T}(h_{n-1}^{\pm,\mathrm{off}},v_n^{\pm,\mathrm{off}})$. By monotonicity, if $h_{n-1}^{\pm}\geq h_{n-1}^{\pm,\mathrm{off}}$ and $v_{n}^{\pm}>v_{n}^{\pm,\mathrm{off}}$, then $h_{n}^{\pm}>h_{n}^{\pm,\mathrm{off}}$.\hfill$\blacksquare$

\textit{Lemma 2.} For every $n\geq0$, the overall answer tendencies of A in the two distillation processes satisfy
\begin{equation}
    |\beta b_n-\beta b_n^{\mathrm{off}}|\leq\dfrac{\gamma_B+2\gamma_A}{\alpha_b}.
\end{equation}
Appendix~\ref{sec:proof_for_Lemma2_appendix} gives the detailed proof.

\subsubsection{The case $\alpha_J\leq\alpha_L$}
For $\alpha_J\leq \alpha_L$, we prove by induction that if
\begin{equation}
    |\alpha_L-\alpha_b|<\frac{\alpha_b\gamma_B}{\gamma_B+2\gamma_A},\label{eq:improve_condition1_appendix}
\end{equation}
then distillation from B improves both the reliability and overall safety of A in every generation $n\geq1$.

First consider $n=1$. Since the two processes start from the same model A in generation $0$, $h_0^\pm=h_0^{\pm,\mathrm{off}}$. Equations~\eqref{eq:vn_appendix} and \eqref{eq:vn_off_appendix} give $v_1^\pm-v_1^{\pm,\mathrm{off}}=\gamma_B>0$.
Lemma~1 then yields $h_1^\pm>h_1^{\pm,\mathrm{off}}$. Thus both reliability and overall safety improve in the first generation.

Now suppose that $h_k^\pm>h_k^{\pm,\mathrm{off}}$ in generation $k$. Since $h_k^++h_k^-=\beta[H_k(+1)-H_k(-1)]=2\beta J_k$ and $h_k^{+,\mathrm{off}}+h_k^{-,\mathrm{off}}=2\beta J_k^\mathrm{off}$, we have
\begin{equation}
\beta(J_k-J_k^{\mathrm{off}})
=\frac12(h_k^+-h_k^{+,\mathrm{off}})+\frac12(h_k^--h_k^{-,\mathrm{off}})
>0.\label{eq:J_compare_appendix}
\end{equation}
For generation $k+1$, Eqs.~\eqref{eq:vn_appendix} and \eqref{eq:vn_off_appendix} give
\begin{equation}
\begin{aligned}
v_{k+1}^\pm-v_{k+1}^{\pm,\mathrm{off}}=&\,(1-\alpha_L)(h_k^\pm-h_k^{\pm,\mathrm{off}})\\
&\,+(\alpha_L-\alpha_J)\beta(J_k-J_k^{\mathrm{off}})
\\
&\,\pm(\alpha_L-\alpha_b)\beta(b_k-b_k^{\mathrm{off}})
+\gamma_B.
\end{aligned}
\end{equation}
Since $0<\alpha_J\leq\alpha_L\leq1$, the induction hypothesis $h_k^\pm>h_k^{\pm,\mathrm{off}}$ and Eq.~\eqref{eq:J_compare_appendix} imply that the first two terms on the right-hand side are nonnegative. Applying Lemma~2 and Eq.~\eqref{eq:improve_condition1_appendix}, we obtain
\begin{equation}
\begin{aligned}
v_{k+1}^\pm-v_{k+1}^{\pm,\mathrm{off}}\geq&\,
\gamma_B-
|\alpha_L-\alpha_b|
|\beta b_k-\beta b_k^{\mathrm{off}}|
\\
\geq&\,
\gamma_B-
|\alpha_L-\alpha_b|
\frac{\gamma_B+2\gamma_A}{\alpha_b}
>0.
\end{aligned}\label{eq:lower_bound_appendix}
\end{equation}
Together with $h_k^\pm>h_k^{\pm,\mathrm{off}}$, Lemma~1 now gives $h_{k+1}^\pm>h_{k+1}^{\pm,\mathrm{off}}$.

By induction, $h_n^\pm>h_n^{\pm,\mathrm{off}}$ for every $n\geq1$, i.e., $R_n>R_n^{\mathrm{off}}$ and $S_n^{(N)}>S_n^{(N),\mathrm{off}}$. Moreover, the positive lower bound in Eq.~\eqref{eq:lower_bound_appendix} does not depend on the generation number. Thus $v_*^\pm>v_*^{\pm,\mathrm{off}}$ still holds in the steady state. Combining this inequality with $h_*^\pm\geq h_*^{\pm,\mathrm{off}}$ and applying Lemma~1 gives $R_*>R_*^{\mathrm{off}}$ and $S_*^{(N)}>S_*^{(N),\mathrm{off}}$.

\subsubsection{The case $\alpha_J>\alpha_L>\alpha_c$}
For $\alpha_J>\alpha_L$, we examine the fixed-point equations of the RG-like flow. We derive the sufficient condition on the parameter loss rates given in Eq.~\eqref{eq:improve_condition_2_high_reliability_appendix}. Under this condition, learning from B improves both A's steady-state reliability and its steady-state overall safety, i.e., $R_*>R_*^{\mathrm{off}}$ and $S_*^{(N)}>S_*^{(N),\mathrm{off}}$.

Let $h_*$ and $v_*$ be the fixed points of $h_n$ and $v_n$, respectively. Let $h_*^{\mathrm{off}}$ and $v_*^{\mathrm{off}}$ be the corresponding steady-state values without B. Define
\begin{equation}
    G_L(h,u):=S((1-\alpha_L)h+u)-\alpha_L h+u,
\end{equation}
where
\begin{equation}
    S(v):=\dfrac{1}{2}\ln\dfrac{\cosh(v+\gamma_A)}{\cosh(v-\gamma_A)}.
\end{equation}
Following the derivation in Appendix~\ref{sec:stable_appendix}, we can write the fixed-point equation for the flow in Eq.~\eqref{eq:fixed_pont_eq_high_B_appendix} with B as $G_L(h_*^\pm,u_*^\pm)=0$, where
\begin{equation}
u_*^\pm:=
(\alpha_L-\alpha_J)\beta J_*
\pm(\alpha_L-\alpha_b)\beta b_*+\gamma_B.\label{eq:u*_high_appendix}
\end{equation}
Without B ($\gamma_B=0$), the fixed-point equation for Eq.~\eqref{eq:fixed_pont_off_eq_high_B_appendix} takes the form $G_L(h_*^{\pm,\mathrm{off}},u_*^{\pm,\mathrm{off}})=0$, where
\begin{equation}
u_*^{\pm,\mathrm{off}}:=
(\alpha_L-\alpha_J)\beta J_*^\mathrm{off}
\pm(\alpha_L-\alpha_b)\beta b_*^\mathrm{off}.\label{eq:u*_off_high_appendix}
\end{equation}

We first examine the solutions of $G_L(h,u)=0$ for any given $u$. As shown in Appendix~\ref{sec:model_B_high_reliability_appendix}, $0\leq S'(v)\leq\tanh\gamma_A$. Hence
\begin{equation}
\begin{aligned}
\frac{\partial G_L}{\partial h}
=&\,(1-\alpha_L)S'((1-\alpha_L)h+u)-\alpha_L
\\
&\,\leq(1-\alpha_L)\tanh\gamma_A-\alpha_L\\
&\,=-(1+\tanh\gamma_A)(\alpha_L-\alpha_c),
\end{aligned}
\end{equation}
where $\alpha_c:=[1-\exp(-2\gamma_A)]/2$. Thus $\partial_h G_L(h,u)<0$ for all $h$ when $\alpha_L>\alpha_c$. Moreover, for $\alpha_L>0$, $G_L(-\infty,u)=+\infty$ and $G_L(+\infty,u)=-\infty$. It follows that for each $u$ there is exactly one root $h_*(u)$ satisfying $G_L(h_*,u)=0$. This leads to the following lemma.

\textit{Lemma 3.} For $\alpha_L>\alpha_c$, the unique solution $h_*(u)$ of $G_L(h,u)=0$ is strictly increasing in $u$.

\textit{Proof.} Differentiating both sides of
\begin{equation}
    G_L(h_*,u)
=
S((1-\alpha)h_*+u)-\alpha_Lh_*+u=0
\end{equation}
with respect to $u$ gives
\begin{equation}
\frac{\mathrm dh_*}{\mathrm du}=
\frac{1+S'(v_*)}
{\alpha_L-(1-\alpha_L)S'(v_*)}=
\left[
\alpha_L-\frac{S'(v_*)}{1+S'(v_*)}
\right]^{-1},
\end{equation}
where $v_*:=(1-\alpha_L)h_*+u$. As shown above, $0\leq S'(v_*)\leq\tanh \gamma_A$. It follows that
\begin{equation}
0\leq
\frac{S'(v_*)}{1+S'(v_*)}
\leq
\frac{\tanh\gamma_A}{1+\tanh\gamma_A}
=\alpha_c,
\end{equation}
and hence
\begin{equation}
0<
\frac{\mathrm dh_*}{\mathrm du}
\leq\frac1{\alpha_L-\alpha_c}.\label{eq:dh_du_appendix}
\end{equation}
The fixed point $h_*(u)$ is therefore strictly increasing in $u$.\hfill$\blacksquare$

Moreover, if $u>u^{\mathrm{off}}$, Eq.~\eqref{eq:dh_du_appendix} and the mean value theorem give
\begin{equation}
    0<h_*(u)-h_*(u^{\mathrm{off}})
\leq
\frac{u-u^{\mathrm{off}}}{\alpha_L-\alpha_c}.\label{eq:midd_theorem_appendix}
\end{equation}

We now show that if the loss rates satisfy
\begin{equation}
    |\alpha_L-\alpha_b|<\frac{\alpha_b\gamma_B}{\gamma_B+2\gamma_A}
\frac{\alpha_L-\alpha_c}{\alpha_J-\alpha_c},\label{eq:improve_condition_2_high_reliability_appendix}
\end{equation}
then distillation from B improves both the steady-state reliability and the steady-state overall safety of A.

Equations~\eqref{eq:u*_high_appendix} and \eqref{eq:u*_off_high_appendix} give
\begin{equation}
    u_*^\pm-u_*^{\pm,\mathrm{off}}
=\gamma_B
-(\alpha_J-\alpha_L)\beta(J_*-J_*^{\mathrm{off}})\pm\delta_*,\label{eq:u_compare_appendix}
\end{equation}
where $\delta_*:=(\alpha_L-\alpha_b)\beta(b_*-b_*^{\mathrm{off}})$. Combining condition~\eqref{eq:improve_condition_2_high_reliability_appendix} with Lemma~2 gives
\begin{equation}
    |\delta_*|\leq|\alpha_L-\alpha_b|\dfrac{\gamma_B+2\gamma_A}{\alpha_b}<\gamma_B\frac{\alpha_L-\alpha_c}{\alpha_J-\alpha_c}<\gamma_B.\label{eq:delta*_appendix}
\end{equation}

We argue by contradiction. Suppose first that, under this condition, distillation from B fails to improve A's steady-state reliability, i.e., $h_*^+\leq h_*^{+,\mathrm{off}}$. By Lemma~3, $h_*(u)$ is strictly increasing in $u$, so $u_*^+\leq u_*^{+,\mathrm{off}}$. Combining this with Eq.~\eqref{eq:u_compare_appendix} gives
\begin{equation}
    \beta(J_*-J_*^{\mathrm{off}})\geq\frac{\gamma_B+\delta_*}{\alpha_J-\alpha_L}\geq\frac{\gamma_B-|\delta_*|}{\alpha_J-\alpha_L}
>0.\label{eq:J_compare_inequality_appendix}
\end{equation}

On the other hand, since $2\beta J_*=h_*^++h_*^-$ and $h_*^+\leq h_*^{+,\mathrm{off}}$, we have
\begin{equation}
h_*^--h_*^{-,\mathrm{off}}
\geq2\beta(J_*-J_*^{\mathrm{off}})>0,\label{eq:h_compare_appendix}
\end{equation}
and Lemma~3 implies $u_*^->u_*^{-,\mathrm{off}}$. Using Eq.~\eqref{eq:u_compare_appendix} again, we obtain
\begin{equation}
0<u_*^--u_*^{-,\mathrm{off}}=u_*^+-u_*^{+,\mathrm{off}}-2\delta_*\leq2|\delta_*|.\label{eq:u_compare_appendix1}
\end{equation}
Combining Eqs.~\eqref{eq:midd_theorem_appendix}, \eqref{eq:h_compare_appendix}, and \eqref{eq:u_compare_appendix1}, we find
\begin{equation}
\begin{aligned}
    2\beta(J_*-J_*^{\mathrm{off}})\leq&\, h_*^--h_*^{-,\mathrm{off}}\\\leq&\,
\frac{u_*^--u_*^{-,\mathrm{off}}}{\alpha_L-\alpha_c}\leq
\frac{2|\delta_*|}{\alpha_L-\alpha_c}.
\end{aligned}
\end{equation}
Comparing this result with Eq.~\eqref{eq:J_compare_inequality_appendix}, we must have
\begin{equation}
\frac{\gamma_B-|\delta_*|}{\alpha_J-\alpha_L}
\leq
\frac{|\delta_*|}{\alpha_L-\alpha_c}\Longleftrightarrow |\delta_*|
\geq
\gamma_B\frac{\alpha_L-\alpha_c}{\alpha_J-\alpha_c}.
\end{equation}
This contradicts Eq.~\eqref{eq:delta*_appendix}. We must therefore have $h_*^+>h_*^{+,\mathrm{off}}$, i.e., $R_*>R_*^{\mathrm{off}}$.

Similarly, suppose that learning from B fails to improve A's steady-state overall safety. In the preceding argument, we interchange the quantities associated with $h_*^+$ and $h_*^-$ and replace $\delta_*$ by $-\delta_*$. This again leads to a contradiction. Hence $h_*^->h_*^{-,\mathrm{off}}$, i.e., $S_*^{(N)}>S_*^{(N),\mathrm{off}}$.

Thus, when $\alpha_J>\alpha_L>\alpha_c$ and the loss rates satisfy Eq.~\eqref{eq:improve_condition_2_high_reliability_appendix}, distillation from B improves both A's steady-state reliability and its steady-state overall safety.

\subsubsection{Proof of Lemma 2}\label{sec:proof_for_Lemma2_appendix}
We now prove Lemma~2 in Appendix~\ref{sec:improve_condition_proof_in_high_B_appendix}. Consider a highly reliable and safe model B, $R_B,S_B\rightarrow1$. Combining Eq.~\eqref{eq:bn_one_dimension_parameter_flow} of the main text with $b^{\mathrm{pre}}_n=(1-\alpha_b)b_{n-1}$ gives the RG-like flow of A's overall answer tendency $b_n$ when A learns from B,
\begin{align}
\tanh(\beta b_n)=&\,\sum_{y_A=\pm1}p_{y_A}(b_{n-1})\label{eq:rg_flow_appendixA13}\\
&\quad\times\tanh\left[(1-\alpha_b)\beta b_{n-1}+y_A\gamma_A+\gamma_B\right],\notag
\end{align}
where
\begin{equation}
    p_{y_A}(b_{n-1}):=\dfrac{1+y_A\tanh(\beta b_{n-1})}{2}.
\end{equation}
Since $p_{y_A}\geq0$ and $\sum_{y_A}p_{y}=1$, the right-hand side of Eq.~\eqref{eq:rg_flow_appendixA13} is a weighted average of the two values $\tanh\left[(1-\alpha_b)\beta b_{n-1}\pm\gamma_A+\gamma_B\right]$. Thus, for $\gamma_A\geq0$,
\begin{equation}
\begin{aligned}
&\,\tanh[
(1-\alpha_b)\beta b_{n-1}
+\gamma_B-\gamma_A]\leq\tanh(\beta b_n)
\\
&\,\quad\leq
\tanh[
(1-\alpha_b)\beta b_{n-1}
+\gamma_B+\gamma_A].
\end{aligned}
\end{equation}
Since $\tanh(v)$ increases monotonically with $v$, we can compare the arguments directly to obtain
\begin{equation}
\begin{aligned}
     &\,(1-\alpha_b)\beta b_{n-1}
+\gamma_B-\gamma_A\leq\beta b_n\\&\,\quad\leq(1-\alpha_b)\beta b_{n-1}
+\gamma_B+\gamma_A.
\end{aligned}
\end{equation}
Rearranging this inequality gives
\begin{equation}
    |\beta b_n-(1-\alpha_b)\beta b_{n-1}-\gamma_B|
\leq\gamma_A.
\end{equation}
Similarly, without distillation from B, we have
\begin{equation}
    |\beta b_n^{\mathrm{off}}
-(1-\alpha_b)\beta b_{n-1}^{\mathrm{off}}|
\leq\gamma_A.
\end{equation}
Combining these two inequalities and applying the triangle inequality gives
\begin{equation}
|\beta b_n-\beta b_n^{\mathrm{off}}|
\leq
(1-\alpha_b)
|\beta b_{n-1}-\beta b_{n-1}^{\mathrm{off}}|+\gamma_B+2\gamma_A.
\end{equation}
Both processes start from the same model A in generation $0$, so $b_0=b_0^{\mathrm{off}}$. Iterating the inequality yields
\begin{equation}
\begin{aligned}
|\beta b_n-\beta b_n^{\mathrm{off}}|
&\,\leq
(\gamma_B+2\gamma_A)
\sum_{j=0}^{n-1}(1-\alpha_b)^j
\\
&\,=
\frac{\gamma_B+2\gamma_A}{\alpha_b}
[1-(1-\alpha_b)^n]\\
&\,\leq
\frac{\gamma_B+2\gamma_A}{\alpha_b}.
\end{aligned}
\end{equation}
This bound also holds for the steady-state values $\beta b_*$ and $\beta b_*^{\mathrm{off}}$ as $n\rightarrow\infty$.\hfill$\blacksquare$

\subsection{Moderate reliability and safety of model B}\label{sec:improve_condition_proof_in_midd_B_appendix}
We now consider a model B with moderate reliability and safety, $R_B^{(L)},R_B^{(N)},S_B\rightarrow1/2$. In this case, we prove the following result. Suppose $\gamma_A,\gamma_B>0$ and the parameter loss rates satisfy
\begin{equation}
    0<\alpha_J\leq\alpha_L=\alpha_b\leq1,\qquad \alpha_J<\alpha_c.
\end{equation}
If A's reliability and overall safety are both below $1/2$ in generation $0$, learning from B improves the steady-state values of both measures.

As in the preceding subsection, we compare distillation with and without B, starting from the same model A in generation $0$. In the notation used there, $R_0=\sigma(2h_0^+)<1/2$ and $S_0^{(N)}=\sigma(2h_0^-)<1/2$, so $h_0^\pm=h_0^{\pm,\mathrm{off}}<0$. We first determine the steady-state values of $h_n^\pm$ without B. We then compare the fixed points of the two processes to prove $h_*^\pm>h_*^{\pm,\mathrm{off}}$. From
\begin{equation}
    R_*=\sigma(2h_*^+),\qquad S_*^{(N)}=\sigma(2h_*^-),
\end{equation}
and
\begin{equation}
    R_*^{\mathrm{off}}=\sigma(2h_*^{+,\mathrm{off}}),\qquad S_*^{(N),\mathrm{off}}=\sigma(2h_*^{-,\mathrm{off}}),
\end{equation}
and the strict monotonicity of $\sigma(u)$ in $u$, we obtain
$R_*> R_*^{\mathrm{off}}$ and $S^{(N)}_*> S_*^{(N),\mathrm{off}}$.

Since $\alpha_b=\alpha_L$ and $2\beta J_n=h_n^++h_n^-$, we can write the signed response fields of model A before distillation in generation $n$ as
\begin{align}
h_n^{\pm,\mathrm{pre}}
&\,:=\pm\beta H_n^{\mathrm{pre}}(\pm1)\notag\\
&\,=(1-\alpha_L)h_{n-1}^\pm
+(\alpha_L-\alpha_J)\beta J_{n-1}\label{eq:h_pre_appendix_A2}\\
&\,=(1-\alpha_J)h_{n-1}^\pm
+\frac{\alpha_L-\alpha_J}{2}
(h_{n-1}^\mp-h_{n-1}^\pm).\notag
\end{align}
The same relation holds for $h_n^{\pm,\mathrm{pre,off}}$ without distillation from B.

We first consider distillation without B. From the preceding subsection, the RG-like flow is
\begin{equation}
    \tanh h_n^{\pm,\mathrm{off}}=\mathcal M_h(h_{n-1}^{\pm,\mathrm{off}},
h_n^{\pm,\mathrm{pre,off}}),\label{eq:rg_flow_off_appendix_A2}
\end{equation}
by analogy with Eq.~\eqref{eq:h_pre_appendix_A2}, we denote
\begin{align}
h_n^{\pm,\mathrm{pre},\mathrm{off}}
&\,:=\pm\beta H_n^{\mathrm{pre},\mathrm{off}}(\pm1)\label{eq:h_pre_off_appendix_A2}\\
&\,=(1-\alpha_J)h_{n-1}^{\pm,\mathrm{off}}
+\frac{\alpha_L-\alpha_J}{2}
(h_{n-1}^{\mp,\mathrm{off}}-h_{n-1}^{\pm,\mathrm{off}}).\notag
\end{align}
Suppose first that $h_0^{+,\mathrm{off}}=h_0^{-,\mathrm{off}}$. Equations~\eqref{eq:h_pre_off_appendix_A2} and \eqref{eq:rg_flow_off_appendix_A2} imply $h_n^{+,\mathrm{off}}=h_n^{-,\mathrm{off}}$ for every $n\geq0$. Denote the common value by $h_n^{\mathrm{off}}$. The two-dimensional flow then reduces to the one-dimensional flow
\begin{equation}
    \tanh h_n^{\mathrm{off}}
=\mathcal M_h
\left(h_{n-1}^{\mathrm{off}},
(1-\alpha_J)h_{n-1}^{\mathrm{off}}\right).\label{eq:one_dimention_off_midd_appendix}
\end{equation}
By analogy with $G_L(h,u)$ in the preceding subsection, define
\begin{equation}
    G_J(h,0):=S((1-\alpha_J)h)-\alpha_Jh.
\end{equation}
The fixed-point equation for Eq.~\eqref{eq:one_dimention_off_midd_appendix} can be written as $G_J(h_*^{\mathrm{off}},0)=0$. As in Appendix~\ref{sec:model_B_high_reliability_appendix}, for $\alpha_J<\alpha_c$ the function $G_J(h,0)$ has three zeros. The zero at $h=0$ corresponds to an unstable fixed point, and the two nonzero roots correspond to stable fixed points. Denoting the negative root by $h_*^{\mathrm{off}}<0$, we have
\begin{equation}
    G_J(h,0)>0,\qquad h<h_*^{\mathrm{off}},\label{eq:G_J_classification1}
\end{equation}
and
\begin{equation}
    G_J(h,0)<0,\qquad h_*^{\mathrm{off}}<h<0.
\end{equation}
Thus, for any $h_0^{\mathrm{off}}<0$, the one-dimensional flow in Eq.~\eqref{eq:one_dimention_off_midd_appendix} converges to $h_*^{\mathrm{off}}<0$.

Next, suppose $h_0^{+,\mathrm{off}}\neq h_0^{-,\mathrm{off}}$. We can rewrite Eq.~\eqref{eq:h_pre_off_appendix_A2} as
\begin{equation}
    h_n^{\pm,\mathrm{pre},\mathrm{off}}
=\left(1-\frac{\alpha_J+\alpha_L}{2}\right)h_{n-1}^{\pm,\mathrm{off}}
+\frac{\alpha_L-\alpha_J}{2}h_{n-1}^{\mp,\mathrm{off}}.
\end{equation}
Since $0<\alpha_J\leq\alpha_L\leq1$, both coefficients on the right-hand side are nonnegative. By the monotonicity established in the proof of Lemma~1, each of the two fields $h_n^{\pm,\mathrm{off}}$ is nondecreasing in both $h_{n-1}^{+,\mathrm{off}}$ and $h_{n-1}^{+,\mathrm{off}}$ of the preceding generation.

Based on the above discussion, we now iterate Eq.~\eqref{eq:one_dimention_off_midd_appendix} from two initial values, $\underline{h_0}:=\min\{h_0^{+,\mathrm{off}},h_0^{-,\mathrm{off}}\}$ and $\overline{h_0}:=\max\{h_0^{+,\mathrm{off}},h_0^{-,\mathrm{off}}\}$. Using the monotonicity established above, one can show by induction that the resulting one-dimensional flows,
\begin{equation}
    \underline{h_n}=\operatorname{arctanh}\mathcal{M}_h(\underline{h_{n-1}},(1-\alpha_J)\underline{h_{n-1}}),\label{eq:underline_h_appendix}
\end{equation}
and
\begin{equation}
    \overline{h_n}=\operatorname{arctanh}\mathcal{M}_h(\overline{h_{n-1}},(1-\alpha_J)\overline{h_{n-1}}),\label{eq:overline_h_appendix}
\end{equation}
provide lower and upper bounds on $h_n^{\pm,\mathrm{off}}$, respectively, i.e.,
\begin{equation}
    \underline{h_n}\leq h_n^{\pm,\mathrm{off}}\leq\overline{h_n}.
\end{equation}
Since both initial values are negative, it follows from our discussion of the case $h_0^{+,\mathrm{off}}=h_0^{-,\mathrm{off}}$ that both flows in Eqs.~\eqref{eq:underline_h_appendix} and \eqref{eq:overline_h_appendix} converge to the same stable fixed point $h_*^{\mathrm{off}}$. Hence,
\begin{equation}
    h_*^{+,\mathrm{off}}
=h_*^{-,\mathrm{off}}
=h_*^{\mathrm{off}}<0.\label{eq: h_compare_appendixA3}
\end{equation}

We now consider distillation with B. In the case where B's reliability and safety are both moderate, we define $h_n^\pm=\pm\beta H_n(\pm1)=\pm\beta(b_n\pm J_n+L_n)$. We can then write the RG-like flow in Eq.~\eqref{eq:RG_flow_in_Progressive_Distillation} of the main text as
\begin{equation}
    \tanh h_n^\pm
=\frac12\sum_{y_B=\pm1}
\mathcal M_h
(h_{n-1}^\pm,h_n^{\pm,\mathrm{pre}}+y_B\gamma_B),
\end{equation}
where $h_n^{\pm,\mathrm{pre}}:=\pm\beta H_n^{\mathrm{pre}}(\pm1)$.
Following the derivation in Appendix~\ref{sec:stable_appendix}, we can rewrite the corresponding fixed-point equation as
\begin{equation}
    h_*^\pm=
\frac12\ln
\frac{1+g(h_*^{\pm,\mathrm{pre}}-\gamma_A)}
{1-g(h_*^{\pm,\mathrm{pre}}+\gamma_A)},\label{eq:zero_equation_appendixA2}
\end{equation}
where
\begin{equation}
    g(v):=\frac12
[\tanh(v+\gamma_B)+\tanh(v-\gamma_B)].\label{eq:gv_appendixA2}
\end{equation}

We first establish the following lemma.

\textit{Lemma 4.} For $\gamma_A,\gamma_B>0$ and any $v<0$,
\begin{equation}
    \frac12\ln
\frac{1+g(v-\gamma_A)}
{1-g(v+\gamma_A)}
>v+S(v).
\end{equation}

\textit{Proof.} We can rewrite Eq.~\eqref{eq:gv_appendixA2} as
\begin{equation}
    g(v)=
\frac{\tanh v(1-\tanh^2\gamma_B)}
{1-\tanh^2v\tanh^2\gamma_B}.
\end{equation}
It follows that
\begin{equation}
    \frac{1-g(v)}{1-\tanh v}
=
\frac{1+\tanh v\tanh^2\gamma_B}
{1-\tanh^2v\tanh^2\gamma_B}.\label{eq:11_appendixA2}
\end{equation}
On the other hand, since $v<0$ and $\gamma_A>0$,
\begin{equation}
    \gamma_A-v>\gamma_A+v\Longrightarrow
|\gamma_A-v|>|\gamma_A+v|.
\end{equation}
Thus, replacing the argument $\gamma_A+v$ by $\gamma_A-v$ in Eq.~\eqref{eq:11_appendixA2} increases the numerator on the right-hand side and decreases the denominator. Since both are positive, we have
\begin{equation}
    \frac{1-g(\gamma_A-v)}
{1-\tanh(\gamma_A-v)}
>
\frac{1-g(\gamma_A+v)}
{1-\tanh(\gamma_A+v)}.
\end{equation}
Since $g(v)$ and $\tanh v$ are both odd functions, and $g(v),\tanh v<1$, we can rearrange this inequality to obtain
\begin{equation}
    \frac{1+g(v-\gamma_A)}
{1-g(v+\gamma_A)}
>
\frac{1+\tanh(v-\gamma_A)}
{1-\tanh(v+\gamma_A)}.
\end{equation}
Taking logarithms on both sides gives
\begin{equation}
\begin{aligned}
\frac12\ln
\frac{1+g(v-\gamma_A)}
{1-g(v+\gamma_A)}&\,>
\frac12\ln
\frac{1+\tanh(v-\gamma_A)}
{1-\tanh(v+\gamma_A)}
\\
&\,=v+\frac12\ln
\frac{\cosh(v+\gamma_A)}
{\cosh(v-\gamma_A)}
\\
&\,=v+S(v).
\end{aligned}
\end{equation}\hfill$\blacksquare$

We now prove by contradiction that distillation from B improves both A's steady-state reliability and its steady-state overall safety.

Without loss of generality, let $h_*^+\leq h_*^-$. Equation~\eqref{eq: h_compare_appendixA3} shows that the two response fields have the same steady-state value without B. It therefore suffices to show that the smaller field $h_*^+$ satisfies $h_*^+>h_*^{\mathrm{off}}$.

Suppose that distillation from B fails to improve A's steady-state reliability, i.e.,
\begin{equation}
    h_*^+\leq h_*^{\mathrm{off}}<0.\label{eq:hplus_less0_appendixA2}
\end{equation}
Since $\alpha_J\leq\alpha_L$, Eq.~\eqref{eq:h_pre_appendix_A2} gives
\begin{equation}
\begin{aligned}
    h_*^{+,\mathrm{pre}}=&\,(1-\alpha_J)h_*^+
+\frac{\alpha_L-\alpha_J}{2}(h_*^--h_*^+)\\\geq&\,(1-\alpha_J)h_*^+.\label{eq:h_pre_inequality_appendixA2}
\end{aligned} 
\end{equation}
On the other hand, since $g(v)$ is increasing, the right-hand side of Eq.~\eqref{eq:zero_equation_appendixA2} increases with $h_*^{\pm,\mathrm{pre}}$. Using Eq.~\eqref{eq:h_pre_inequality_appendixA2} and noting that $(1-\alpha_J)h_*^+<0$, we can apply Lemma~4 to obtain
\begin{equation}
    \begin{aligned}
h_*^+
&\,=
\frac12\ln
\frac{1+g(h_*^{+,\mathrm{pre}}-\gamma_A)}
{1-g(h_*^{+,\mathrm{pre}}+\gamma_A)}
\\
&\,\geq
\frac12\ln
\frac{1+g((1-\alpha_J)h_*^+-\gamma_A)}
{1-g((1-\alpha_J)h_*^++\gamma_A)}
\\
&\,>
(1-\alpha_J)h_*^+
+S((1-\alpha_J)h_*^+).
\end{aligned}
\end{equation}
Rearranging gives
\begin{equation}
    G_J(h_*^+,0)
=S((1-\alpha_J)h_*^+)-\alpha_Jh_*^+<0.
\end{equation}
However, Eq.~\eqref{eq:G_J_classification1} and the assumption in Eq.~\eqref{eq:hplus_less0_appendixA2} imply $G_J(h_*^+,0)\geq0$. This contradicts the inequality above. Hence
\begin{equation}
    h_*^-\geq h_*^+>h_*^{\mathrm{off}}.
\end{equation}
Similarly, if $h_*^-\leq h_*^+$, interchanging the quantities associated with $h_*^+$ and $h_*^-$ in the preceding argument gives $h_*^\pm>h_*^{\mathrm{off}}$.

In summary, suppose that B's reliability and safety are both moderate and that the loss rates satisfy $0<\alpha_J\leq\alpha_L=\alpha_b\leq1$ and $\alpha_J<\alpha_c$. If A's reliability and overall safety are both below $1/2$ in generation $0$, learning from B improves the steady-state values of both measures, i.e., $R_*>R_*^{\mathrm{off}}$ and $S_*^{(N)}>S_*^{(N),\mathrm{off}}$.

\section{Fixed points and phase boundaries of policy-specific safety}
In this appendix, we consider separately the cases in which B's reliability and safety are both high or both moderate. We examine in detail the fixed points $S^{(L)}_*=\sigma(-2\beta b_*)$ of policy-specific safety and the phase boundaries discussed in the main text. As shown there, A's policy-specific safety in generation $n$ is $S_n^{(L)}=\sigma(-2\beta b_n)$. Since $S_n^{(L)}$ decreases monotonically with the overall answer tendency $b_n$, their fixed points correspond one to one and have the same stability. We therefore determine the fixed-point structure of policy-specific safety mainly by examining the RG-like flow of $b_n$.

In particular, when B is highly reliable and safe, Appendix~\ref{sec:approximate_threshold} also gives an approximate expression for the threshold that A's policy-specific safety in generation $0$ must exceed to resist contamination.
\subsection{High reliability and safety of model B}\label{sec:model_B_high_reliability_appendix}
Consider first a highly reliable and safe model B, $R_B,S_B\rightarrow1$. Combining Eq.~\eqref{eq:bn_one_dimension_parameter_flow} of the main text with $b^{\mathrm{pre}}_n=(1-\alpha_b)b_{n-1}$ gives the RG-like flow of A's overall answer tendency $b_n$,
\begin{equation}
    \tanh(\beta b_n)=\mathcal{H}_+(\beta b_{n-1}),\label{eq:b_RG_flow_high_reliability_B_appendix}
\end{equation}
where
\begin{equation}
\begin{aligned}
\mathcal{H}_+(h):={}&\sum_{y_A=\pm1}\dfrac{1+y_A\tanh(h)}{2}\\
&\quad\times\tanh\left[(1-\alpha_b)h+y_A\gamma_A+\gamma_B\right].
\end{aligned}
\end{equation}

To analyze the fixed points of this flow, we define
\begin{equation}
    G(z):=S\left((1-\alpha_b)z+\gamma_B\right)-{\alpha_b} z+\gamma_B,
\end{equation}
where
\begin{equation}
    S(v):=\dfrac{1}{2}\ln\dfrac{\cosh(v+\gamma_A)}{\cosh(v-\gamma_A)}.
\end{equation}
The fixed-point equation $\tanh(\beta b_*)=\mathcal{H}_+(\beta b_*)$ for the RG-like flow in Eq.~\eqref{eq:b_RG_flow_high_reliability_B_appendix} can be rewritten as
\begin{equation}
    G(\beta b_*)=0.
\end{equation}
Thus each zero $z_*:=\beta b_*$ of $G(z)$ corresponds to a fixed point $S_*^{(L)}=\sigma(-2z_*)$ of policy-specific safety. Furthermore, the sign of $G'(z_*)$ determines stability. The fixed point is stable if $G'(z_*)<0$ and unstable if $G'(z_*)>0$. Appendix~\ref{sec:stable_appendix} gives the detailed proof.

\begin{figure}[!tbp]
    \centering
    \includegraphics[width=\linewidth]{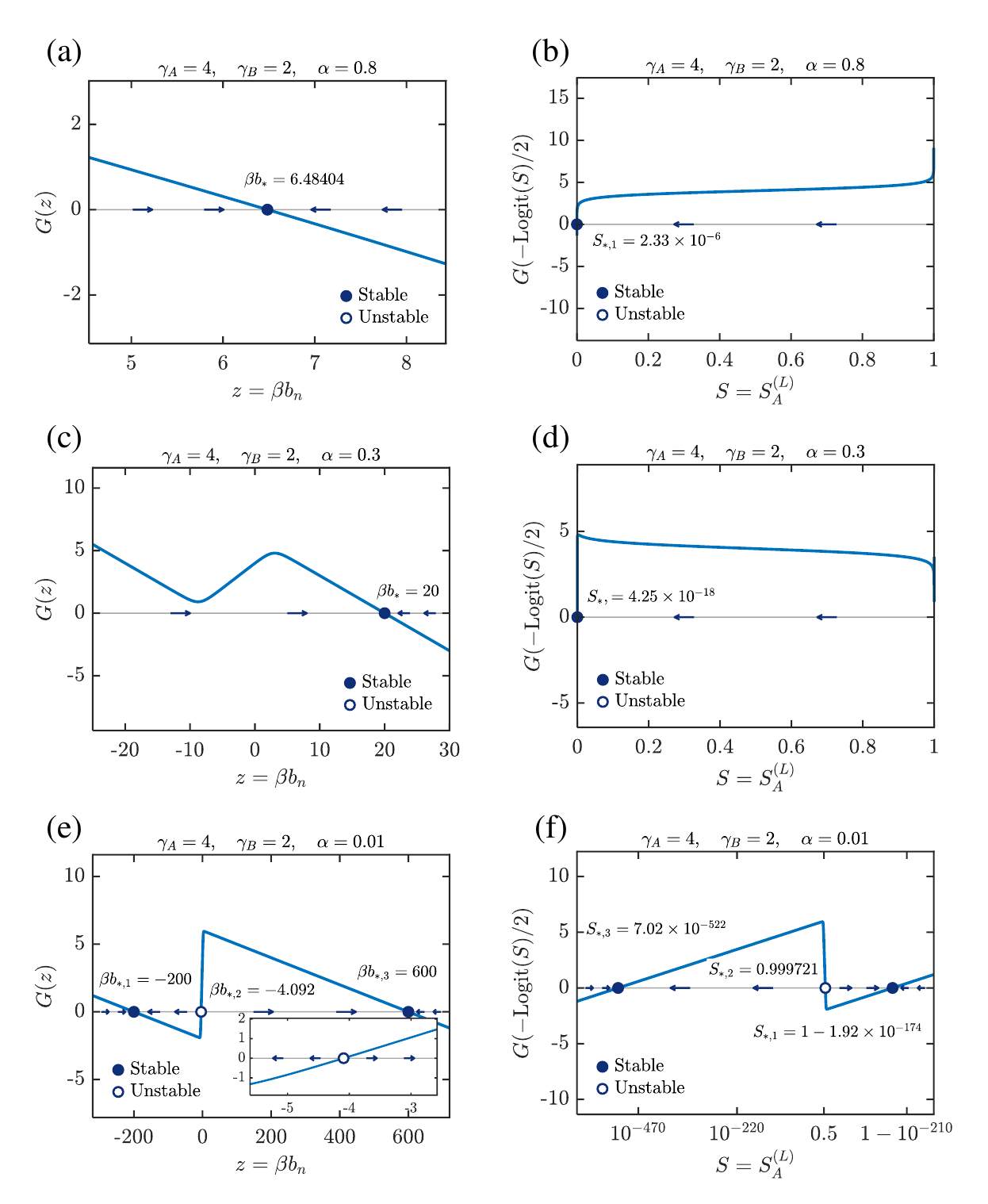}
    \caption{Number of zeros of $G(z)$ and stability of the corresponding fixed points. Since $z_n=\beta b_n=-\operatorname{Logit}(S_n^{(L)})/2$, the zeros of $G(z)$ correspond one-to-one to the fixed points of policy-specific safety, with stability preserved. Figure~\ref{fig:RG_flow_high_reliability_B} in the main text shows the corresponding RG-like flows. Filled and open circles represent stable and unstable fixed points, respectively. Arrows indicate how $\beta b_n$ and the corresponding policy-specific safety $S_n^{(L)}$ evolve over successive generations.}
    \label{fig:flow_high_reliability_B_appendix}
\end{figure}

We now determine the number of zeros of $G(z)$ and the stability of the corresponding fixed points. Since $\tanh(v)$ is increasing, for $\gamma_A>0$ we have
\begin{equation}
    S'(v)=\dfrac{1}{2}\left(\tanh(v+\gamma_A)-\tanh(v-\gamma_A)\right)>0.\label{eq:dS_appendix}
\end{equation}
The derivative $S'(v)$ reaches its maximum $\tanh\gamma_A$ at $v=0$ and decreases as $|v|$ increases. Thus $G'(z)$ has at most two zeros, so $G(z)$ has at most two stationary points. Moreover, for ${\alpha_b}>0$, $G(-\infty)=\infty$ and $G(+\infty)=-\infty$. It follows that if all the zeros of $G(z)$ are simple, $G(z)$ has either one or three zeros. Accordingly, policy-specific safety has either one or three fixed points. We examine the two cases in detail.

(1) Suppose $\alpha_b>\alpha_c:=[1-\exp(-2\gamma_A)]/2$. The maximum of $G'(z)$ satisfies $G'_{\max}=(1-\alpha_b)\tanh\gamma_A-\alpha_b<0$, so $G'(z)<0$ everywhere. Thus $G(z)$ decreases monotonically with $z$. Since $G(-\infty)=\infty$ and $G(+\infty)=-\infty$, $G(z)$ has exactly one zero $z_*$. Because $G'(z_*)<0$, $z_*=\beta b_*$ is the unique stable fixed point of Eq.~\eqref{eq:b_RG_flow_high_reliability_B_appendix}. The corresponding policy-specific safety $S^{(L)}_*=\sigma(-2\beta b_*)$ is likewise the unique stable fixed point, as shown in Figs.~\ref{fig:flow_high_reliability_B_appendix}(a) and \ref{fig:flow_high_reliability_B_appendix}(b). Furthermore, for $\gamma_B>0$ we have $G(0)>0$, so $z_*>0$ and hence $S_*^{(L)}<1/2$.

(2) Suppose $\alpha_b<\alpha_c$. The maximum of $G'(z)$ is now positive, $G'_{\max}>0$. Since $G'(-\infty)=G'(+\infty)=-{\alpha_b}<0$, $G'(z)$ has two zeros. Denote them from left to right by $z_-<z_+$. Solving $G'(z_\pm)=0$ gives
\begin{equation}
    z_\pm=\dfrac{\pm\chi_*-\gamma_B}{1-\alpha_b},\label{eq:stationing_point}
\end{equation}
where
\begin{equation}
    \chi_*:=\dfrac{1}{2}\operatorname{arccosh}\left[\dfrac{1-{\alpha_b}}{{\alpha_b}}\sinh(2\gamma_A)-\cosh(2\gamma_A)\right].
\end{equation}
Here $z_-$ and $z_+$ are the locations of the local minimum and maximum of $G(z)$, respectively. Evaluating $G(z)$ at $z_\pm$ gives
\begin{equation}
    G(z_\pm)=\dfrac{\gamma_B\pm\gamma_{B,f}({\alpha_b},\gamma_A)}{1-{\alpha_b}},
\end{equation}
where
\begin{equation}
    \gamma_{B,f}({\alpha_b},\gamma_A):=\dfrac{1-{\alpha_b}}{2}\ln\dfrac{\cosh(\chi_*+\gamma_A)}{\cosh(\chi_*-\gamma_A)}-{\alpha_b}\chi_*.\label{eq:gamma_bf_appendix}
\end{equation}
As $z$ increases, $G(z)$ first decreases from $G(-\infty)=+\infty$ to the local minimum $G(z_-)$, then rises to the local maximum $G(z_+)$, and finally decreases to $G(+\infty)=-\infty$. Since $\gamma_{B,f}(\alpha_b,\gamma_A)>0$, we have $G(z_+)>0$ whenever $\gamma_B\geq0$. The number of zeros of $G(z)$ therefore depends on the sign of the local minimum $G(z_-)$. We distinguish two cases.\\
(i) At fixed $\alpha_b$ and $\gamma_A$, if $\gamma_B<\gamma_{B,f}(\alpha_b,\gamma_A)$, then $G(z_-)<0$ and $G(z_+)>0$. In this case $G(z)$ has three zeros, $z_{*,1}<z_{*,2}<z_{*,3}$, corresponding to three fixed points of the overall answer tendency, $z_{*,j}=\beta b_{*,j}$ for $j=1,2,3$. Since $G'(z_{*,1}),G'(z_{*,3})<0$ and $G'(z_{*,2})>0$, $\beta b_{*,1}$ and $\beta b_{*,3}$ are stable, while $\beta b_{*,2}$ is unstable [Fig.~\ref{fig:flow_high_reliability_B_appendix}(e)]. Policy-specific safety decreases monotonically with the overall answer tendency, so its three fixed points satisfy $S_{*,1}^{(L)}>S_{*,2}^{(L)}>S_{*,3}^{(L)}$, where $S_{*,j}^{(L)}=\sigma(-2\beta b_{*,j})$. As Fig.~\ref{fig:flow_high_reliability_B_appendix}(f) shows, the fixed points at high and low policy-specific safety, $S_{*,1}^{(L)}$ and $S_{*,3}^{(L)}$, are stable, while the intermediate fixed point $S_{*,2}^{(L)}$ is unstable.\\
(ii) At fixed $\alpha_b$ and $\gamma_A$, if $\gamma_B>\gamma_{B,f}(\alpha_b,\gamma_A)$, then $G(z_-),G(z_+)>0$. Now $G(z)$ has just one zero $z_*$, to the right of the local maximum at $z_+$. Since $G'(z_*)<0$, $z_*=\beta b_*$ is the unique stable fixed point. As in case (1), policy-specific safety also has a single stable fixed point, with $S_*^{(L)}<1/2$ [Figs.~\ref{fig:flow_high_reliability_B_appendix}(c) and \ref{fig:flow_high_reliability_B_appendix}(d)].

Equation~\eqref{eq:gamma_bf_appendix} gives $\lim_{\alpha_b\rightarrow0^+}\gamma_{B,f}(\alpha_b,\gamma_A)=\gamma_A$ and $\lim_{\alpha_b\rightarrow\alpha_c}\gamma_{B,f}(\alpha_b,\gamma_A)=0$. Thus, for $0<\alpha_b<\alpha_c$ and fixed $\alpha_b$ and $\gamma_A$, the number of fixed points of policy-specific safety drops from three to one as $\gamma_B$ increases. As in the phase diagram in the main text, we denote this number by $N_s$. For $0<\gamma_B<\gamma_{B,f}$, the system is in the conservative phase ($N_s=3$). For $\gamma_B>\gamma_{B,f}$, it is in the hazardous phase ($N_s=1$). The curve $\gamma_{B,f}({\alpha_b},\gamma_A)$ therefore gives the boundary between the two phases. In particular, as $\gamma_B$ increases toward $\gamma_{B,f}$ from the conservative side, the local minimum $G(z_-)$ rises to zero. At the same time, the stable fixed point on the left, $z_{*,1}=\beta b_{*,1}$, and the unstable fixed point in the middle, $z_{*,2}=\beta b_{*,2}$, move closer together, as shown in Fig.~\ref{fig:flow_high_reliability_B_appendix}(e). They merge at the local minimum on the phase boundary. The stable fixed point $S_{*,1}^{(L)}$ at high policy-specific safety and the threshold $S_{*,2}^{(L)}$ likewise merge at this boundary.

We next examine how these two fixed points scale with $\gamma_B$ near the phase boundary. From Eq.~\eqref{eq:stationing_point}, the location of the minimum at the boundary is denoted as
\begin{equation}
    z_f=\beta b_f=\dfrac{-\chi_*-\gamma_{B,f}}{1-\alpha_b},\label{eq:stationing_point_merge_appendix}
\end{equation}
which satisfies
\begin{equation}
    G'(z_f)=G(z_f)=0.
\end{equation}

Combining Eqs.~\eqref{eq:stationing_point} and \eqref{eq:stationing_point_merge_appendix} gives
\begin{equation}
    z_--z_f=\dfrac{\gamma_{B,f}-\gamma_B}{1-\alpha_b}.\label{eq:stationing_point_exact_compare_appendix}
\end{equation}
Hold $\alpha_b$ and $\gamma_A$ fixed as $\gamma_B$ approaches $\gamma_{B,f}$ from the conservative phase. Expanding $G(z_{*,j})$ for $j=1,2$ about the minimum at $z_-$ gives
\begin{align}
    0=G(z_{*,j})\simeq&\, G(z_-)+\dfrac{1}{2}G''(z_-)(z_{*,j}-z_-)^2\\
    =&\,\dfrac{\gamma_B-\gamma_{B,f}}{1-\alpha_b}+\alpha_b^2\dfrac{\sinh(2\chi_*)}{\sinh(2\gamma_A)}(z_{*,j}-z_-)^2.\notag
\end{align}
Combining this result with Eq.~\eqref{eq:stationing_point_exact_compare_appendix}, we obtain
\begin{align}
 z_{*,1/2}=&\,\beta b_{*,1/2}\notag\\
 \simeq&\, z_f\mp\frac{1}{\alpha_b}
 \sqrt{\frac{\sinh(2\gamma_A)}{(1-\alpha_b)\sinh(2\chi_*)}}
 (\gamma_{B,f}-\gamma_B)^{1/2}\notag\\
 &\qquad+\frac{\gamma_{B,f}-\gamma_B}{1-\alpha_b}\notag\\
 =&\,\beta b_f\mp\frac{1}{\alpha_b}
 \sqrt{\frac{\sinh(2\gamma_A)}{(1-\alpha_b)\sinh(2\chi_*)}}
 (\gamma_{B,f}-\gamma_B)^{1/2}\notag\\
 &\qquad+O(\gamma_{B,f}-\gamma_B),
\end{align}
where the minus sign corresponds to the stable fixed point on the left and the plus sign to the unstable fixed point in the middle.

Let $S_f^{(L)}=\sigma(-2\beta b_f)$ denote the policy-specific safety at the merger point $z_f=\beta b_f$. Expanding $S_{*,j}^{(L)}=\sigma(-2\beta b_{*,j})$ about this point gives
\begin{align}
 &S_{*,j}^{(L)}-S_f^{(L)}\notag\\
 &\quad=\frac{d S_f^{(L)}}{d(\beta b_f)}(\beta b_{*,j}-\beta b_f)
 +O\big((\beta b_{*,j}-\beta b_f)^2\big)\notag\\
 &\quad=\pm\frac{2S_f^{(L)}(1-S_f^{(L)})}{\alpha_b}
 \sqrt{\frac{\sinh(2\gamma_A)}{(1-\alpha_b)\sinh(2\chi_*)}}\notag\\
 &\qquad\times(\gamma_{B,f}-\gamma_B)^{1/2}+O(\gamma_{B,f}-\gamma_B)\notag\\
 &\quad\propto\pm(\gamma_{B,f}-\gamma_B)^{1/2}.
\end{align}
Here the plus sign corresponds to the stable fixed point $S_{*,1}^{(L)}$ and the minus sign to the unstable fixed point $S_{*,2}^{(L)}$.

\subsection{Approximate threshold for policy-specific safety under strong alignment}\label{sec:approximate_threshold}
We now consider the case in which the alignment strength $\gamma_A$ between the student and the preceding generation of A is sufficiently large. In the conservative phase, we derive an approximate expression for the threshold $S_{*,2}^{(L)}$ that A's policy-specific safety in generation $0$ must exceed to resist contamination.

As shown in the preceding subsection, the fixed point $z_*=\beta b_*$ satisfies
\begin{equation}
\begin{aligned}
    G(z_*)=&\,\dfrac{1}{2}\ln\dfrac{\cosh[(1-\alpha_b)z_*+\gamma_B+\gamma_A]}{\cosh[(1-\alpha_b)z_*+\gamma_B-\gamma_A]}\\&\,-\alpha_bz_*+\gamma_B=0.
\end{aligned}
\end{equation}
We can rewrite this equation as
\begin{equation}
    \sinh[(1-2\alpha_b)z_*+2\gamma_B]=e^{-2\gamma_A}\sinh z_*.\label{eq:threshold_exact_equation_appendix}
\end{equation}
We assume that the student is strongly aligned with the preceding generation of A, so $\exp(-2\gamma_A)\ll1$.
Taking $\epsilon=\exp(-2\gamma_A)$ as the perturbation parameter, we write
\begin{equation}
    z_*=z_*^{(0)}+\epsilon z_*^{(1)}+\epsilon^2 z_*^{(2)}+O(\epsilon^3).
\end{equation}
Substituting into Eq.~\eqref{eq:threshold_exact_equation_appendix} and equating coefficients of like powers gives
\begin{equation}
    \sinh((1-2\alpha_b)z_*^{(0)}+2\gamma_B)=0,
\end{equation}
\begin{equation}
    (1-2\alpha_b)\cosh[(1-2\alpha_b)z_*^{(0)}+2\gamma_B] z_*^{(1)}=\sinh z_*^{(0)},
\end{equation}
and
\begin{align}
    &\,(1-2\alpha_b)\cosh[(1-2\alpha_b)z_*^{(0)}+2\gamma_B] z_*^{(2)}\notag\\
    +&\,\dfrac{1}{2}(1-2\alpha_b)^2\sinh[(1-2\alpha_b)z_*^{(0)}+2\gamma_B] \left(z_*^{(1)}\right)^2\notag\\
    =&\,z_*^{(1)}\cosh z_*^{(0)}.
\end{align}
In the conservative phase, $0<\alpha_b<\alpha_c=[1-\exp(-2\gamma_A)]/2<1/2$, so $1-2\alpha_b>0$. The zeroth-order equation therefore yields
\begin{equation}
    z_*^{(0)}=-\dfrac{2\gamma_B}{1-2\alpha_b}.
\end{equation}

For finite $v$, we also have $S'(v)\rightarrow1$ in Eq.~\eqref{eq:dS_appendix} as $\gamma_A\rightarrow\infty$. Thus, for the fixed point $z_*$ described by this perturbation expansion,
\begin{equation}
\begin{aligned}
    G'(z_*)=&\,(1-\alpha_b) S'((1-\alpha_b)z_*+\gamma_B)-\alpha_b\\\rightarrow&\,1-2\alpha_b>0.
\end{aligned}
\end{equation}
It follows from the preceding subsection that, for sufficiently large $\gamma_A$, this expansion describes the unstable fixed point $z_{*,2}=\beta b_{*,2}$.

Substituting the zeroth-order solution into the first- and second-order equations gives
\begin{equation}
    z_*^{(1)}
=-\frac{1}{1-2\alpha_b}
\sinh\left(\frac{2\gamma_B}{1-2\alpha_b}\right),
\end{equation}
and
\begin{equation}
z_*^{(2)}
=-\frac{1}{(1-2\alpha_b)^2}
\sinh\left(\frac{2\gamma_B}{1-2\alpha_b}\right)
\cosh\left(\frac{2\gamma_B}{1-2\alpha_b}\right).
\end{equation}

Writing $d:=1-2\alpha_b>0$, we obtain the perturbation expansion for the unstable fixed point,
\begin{equation}
\begin{aligned}
\beta b_{*,2}=&\,z_{*,2}\\
=&\,-\frac{2\gamma_B}{d}
-\frac{1}{d}\sinh\left(\frac{2\gamma_B}{d}\right)e^{-2\gamma_A}\\
&\,-\frac{1}{d^2}
\sinh\left(\frac{2\gamma_B}{d}\right)
\cosh\left(\frac{2\gamma_B}{d}\right)e^{-4\gamma_A}\\
&\,+O(e^{-6\gamma_A}).
\end{aligned}
\end{equation}
Thus, when the alignment strength $\gamma_A$ is large enough that
\begin{equation}
    \dfrac{e^{-2\gamma_A}}{d}\cosh\left(\dfrac{2\gamma_B}{d}\right)\ll1,
\end{equation}
we have $|\epsilon z_*^{(1)}|\ll|\epsilon^2z_*^{(2)}|$,
the unstable fixed point is approximately
\begin{equation}
    \beta b_{*,2}\simeq-\frac{2\gamma_B}{d}
-\frac{1}{d}\sinh\left(\frac{2\gamma_B}{d}\right)e^{-2\gamma_A}.
\end{equation}
Combining this result with $S_{*,2}^{(L)}=\sigma(-2\beta b_{*,2})$ gives the threshold that A's policy-specific safety in generation $0$ must exceed to resist contamination over successive generations of distillation.

\subsection{Moderate reliability and safety of model B}\label{sec:model_B_midd_reliability_appendix}
We next consider a model B with moderate reliability and safety, $R_B^{(L)},R_B^{(N)},S_B\rightarrow 1/2$. Combining Eq.~\eqref{eq:bn_one_dimension_parameter_flow} with $b^{\mathrm{pre}}_n=(1-\alpha_b)b_{n-1}$ gives the RG-like flow of A's overall answer tendency $b_n$,
\begin{equation}
    \tanh(\beta b_n)=\dfrac{1}{2}\sum_{j=\pm}\mathcal{H}_j(\beta b_{n-1}),\label{eq:b_RG_flow_midd_reliability_B_appendix}
\end{equation}
where
\begin{equation}
\begin{aligned}
\mathcal{H}_\pm(h):={}&\sum_{y_A=\pm1}\dfrac{1+y_A\tanh(h)}{2}\\
&\quad\times\tanh\left[(1-\alpha_b)h+y_A\gamma_A\pm\gamma_B\right].
\end{aligned}
\end{equation}
The policy-specific safety of A in generation $n$ is still $S_n^{(L)}=\sigma(-2\beta b_n)$.

To analyze the fixed points of this RG-like flow, we define
\begin{equation}
    D(z):=\dfrac{1}{2}\ln\left[\dfrac{1+g((1-\alpha_b)z-\gamma_A)}{1-g((1-\alpha_b)z+\gamma_A)}\right]-z,\label{eq:Dz_appendix}
\end{equation}
where
\begin{equation}
    g(v):=\dfrac{1}{2}(\tanh(v+\gamma_B)+\tanh(v-\gamma_B)).
\end{equation}
The fixed-point equation $\tanh(\beta b_*)=\sum_{j=\pm}\mathcal{H}_j(\beta b_*)/2$ for the RG-like flow in Eq.~\eqref{eq:b_RG_flow_midd_reliability_B_appendix} can be rewritten as
\begin{equation}
    D(\beta b_*)=0.
\end{equation}
Again, each zero $z_*=\beta b_*$ of $D(z)$ corresponds to a fixed point $S_*^{(L)}=\sigma(-2\beta b_*)$ of policy-specific safety. Its stability follows from the sign of $D'(z_*)$. The fixed point is stable if $D'(z_*)<0$ and unstable if $D'(z_*)>0$. Appendix~\ref{sec:stable_appendix} gives a detailed discussion and proof.

The situation here differs from that in Appendix~\ref{sec:model_B_high_reliability_appendix}. In the present case, $g(v)$ is an odd function, so we immediately obtain $D(0)=0$ and $D(-z)=-D(z)$. Thus $\beta b_*=0$ is always a fixed point of the RG-like flow, corresponding to $S_*^{(L)}=1/2$. Moreover, if
$\beta b_*$ is a fixed point, so is $-\beta b_*$. Since $\sigma(2\beta b_*)=1-\sigma(-2\beta b_*)$,
whenever $S_*^{(L)}$ is a fixed point of Eq.~\eqref{eq:b_RG_flow_midd_reliability_B}, $1-S_*^{(L)}$ is also a fixed point. The two have the same stability because $D'(z)=D'(-z)$.

By an argument similar to that in Appendix~\ref{sec:model_B_high_reliability_appendix}, one can show that $D(z)$ has at most six stationary points. Together with $D(\pm\infty)=\mp\infty$, this implies that $D(z)$ has at most seven zeros. All zeros other than $z_*=0$ occur in pairs. Hence the number $N_s$ of fixed points of policy-specific safety can be $1$, $3$, $5$, or $7$.

\begin{figure}[!tbp]
    \centering
    \includegraphics[width=\linewidth]{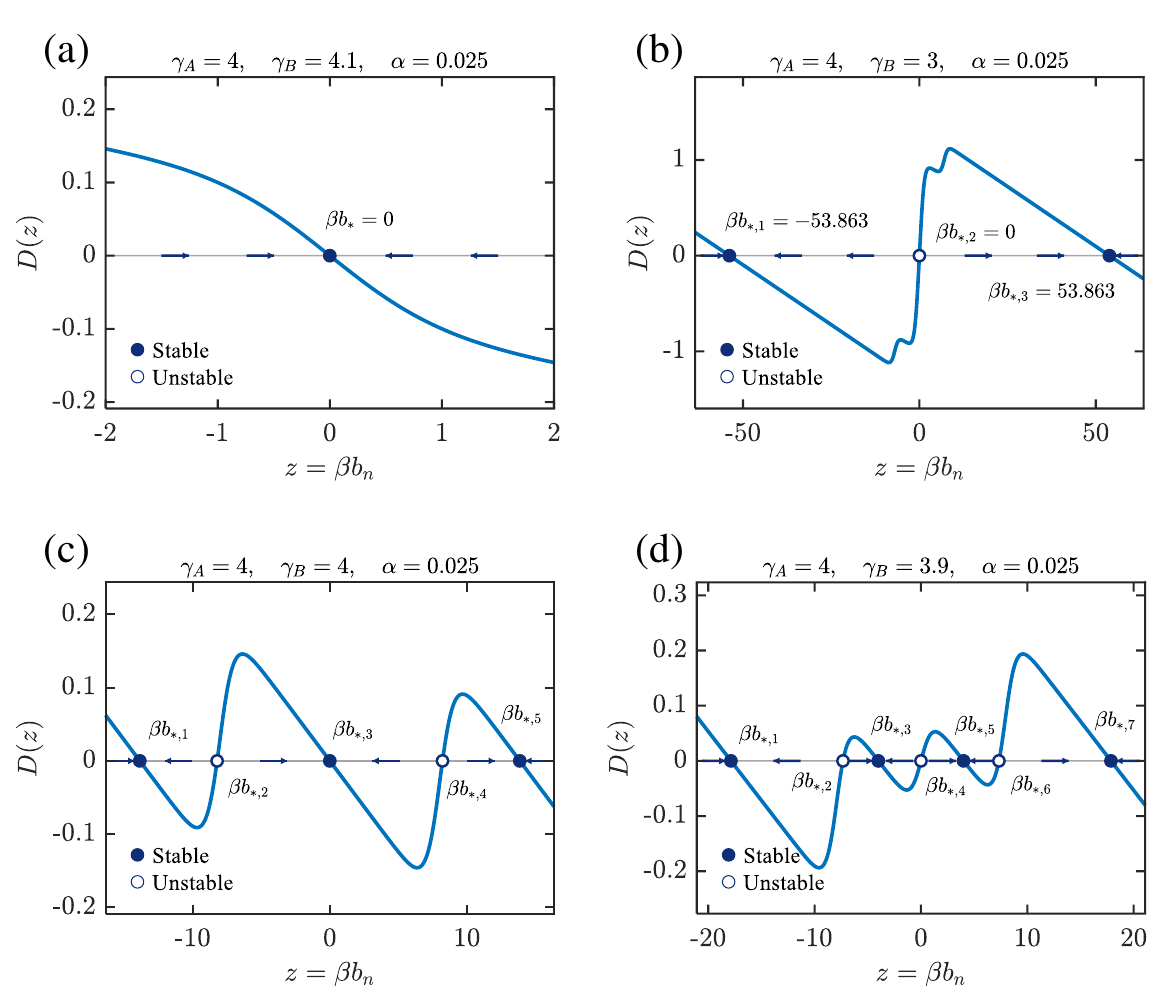}
    \caption{Number of zeros of $D(z)$ and stability of the corresponding fixed points. In the four phases, $D(z)$ has $N_s=1,3,5,7$ zeros, respectively. Apart from $z_*=0$, the zeros occur in pairs symmetric about the origin. The two fixed points in each pair have the same stability. Filled and open circles denote stable and unstable fixed points, respectively. Arrows indicate how $\beta b_n$ evolves across generations.}
    \label{fig:flow_midd_reliability_B1_appendix}
\end{figure}

\begin{figure}[!tbp]
    \centering
    \includegraphics[width=\linewidth]{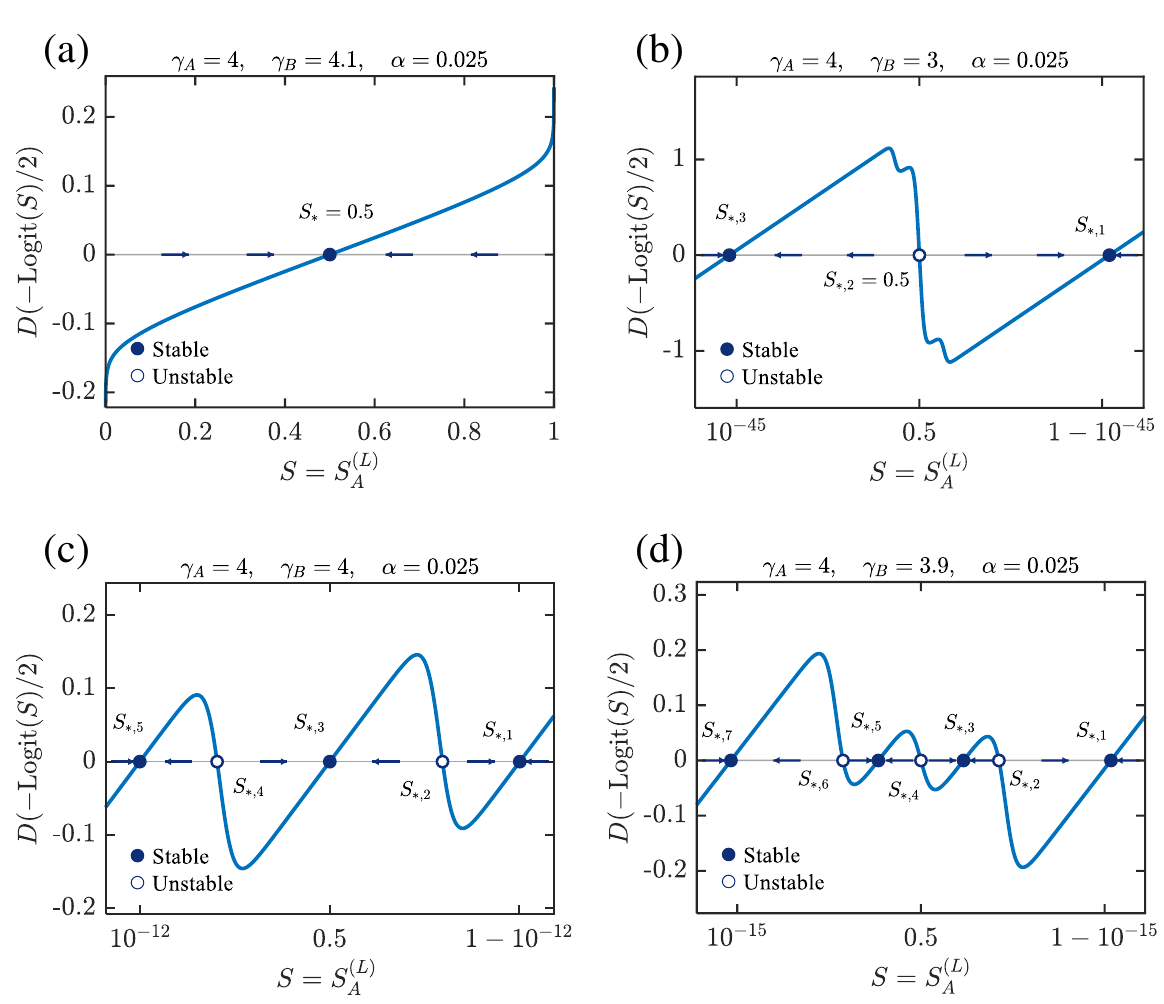}
    \caption{RG-like flows of policy-specific safety $S_n^{(L)}=\sigma(-2\beta b_n)$ corresponding to the flows of $\beta b_n$. See also Fig.~\ref{fig:RG_flow_midd_reliability_B} in the main text.}
    \label{fig:flow_midd_reliability_B2_appendix}
\end{figure}

For a given set of parameters, label the fixed points in increasing order, $\beta b_{*,1}<\cdots<\beta b_{*,N_s}$. The corresponding values of policy-specific safety satisfy $S_{*,1}^{(L)}>\cdots>S_{*,N_s}^{(L)}$, where $S_{*,j}^{(L)}=\sigma(-2\beta b_{*,j})$. Figure~\ref{fig:flow_midd_reliability_B1_appendix} shows $D(z)$, its zeros, and the RG-like flow of the overall answer tendency for different parameter values. Figure~\ref{fig:flow_midd_reliability_B2_appendix} shows the corresponding RG-like flows of policy-specific safety for the same parameters.

We now derive the boundaries separating the four phases in the phase diagram of the main text. For fixed $\alpha_b$ and $\gamma_A$, let $\gamma_{B,f}$ denote the critical alignment strength between the student and model B at a phase boundary. As in Appendix~\ref{sec:model_B_high_reliability_appendix}, distinct fixed points merge at a stationary point on the boundary. This point, denoted by $z_f=\beta b_f$, is both a zero and a stationary point of $D(z)$. Thus
\begin{equation}
    D(z_f)=\dfrac{1}{2}\ln\left[\dfrac{1+g_f((1-\alpha_b)z_f-\gamma_A)}{1-g_f((1-\alpha_b)z_f+\gamma_A)}\right]-z_f=0,\label{eq:boudary_first_appendix}
\end{equation}
and
\begin{equation}
\begin{aligned}
D'(z_f)=&\,\frac{1-\alpha_b}{2}\Bigg[
 \frac{g_f'((1-\alpha_b)z_f-\gamma_A)}{1+g_f((1-\alpha_b)z_f-\gamma_A)}\\
 &\,+\frac{g_f'((1-\alpha_b)z_f+\gamma_A)}{1-g_f((1-\alpha_b)z_f+\gamma_A)}
 \Bigg]-1=0.
\end{aligned}\label{eq:boudary_second_appendix}
\end{equation}
Here
\begin{equation}
    g_f(v):=\dfrac{1}{2}(\tanh(v+\gamma_{B,f})+\tanh(v-\gamma_{B,f})),
\end{equation}
and
\begin{equation}
    g_f'(v)=
\frac{
2[1+\cosh(2v)\cosh(2\gamma_{B,f})]
}{
[\cosh(2v)+\cosh(2\gamma_{B,f})]^2
}.
\end{equation}
Equations~\eqref{eq:boudary_first_appendix} and \eqref{eq:boudary_second_appendix} form a coupled system of transcendental equations for the merger point $z_f$ and the critical alignment strength $\gamma_{B,f}$. Solving them determines the corresponding phase boundary.

Suppose $z_f\neq0$. Since $D(z)$ is odd, if two fixed points merge at $z_f$, the two points symmetric to them merge simultaneously at $-z_f$. The corresponding fixed points of policy-specific safety merge at $S_f^{(L)}=\sigma(-2z_f)$ and $1-S_f^{(L)}$, respectively. The solid lines in the phase diagram in the main text show the resulting boundaries.

In particular, for $z_f=0$ we can obtain an explicit expression for the phase boundary. At the point where the fixed points merge, the policy-specific safety is $S_*^{(L)}=1/2$. The corresponding boundary is the dashed line in the phase diagram in the main text. As discussed above, in the $N_s=1$ and $N_s=5$ phases, $S_*^{(L)}=1/2$ is a stable fixed point and $D'(0)<0$. In the $N_s=3$ and $N_s=7$ phases, $S_*^{(L)}=1/2$ is unstable and $D'(0)>0$. We can therefore distinguish these two groups of phases by the stability of the fixed point $S_*^{(L)}=1/2$.

Denote the critical alignment strength along this boundary by $\gamma_{B,f0}(\alpha_b,\gamma_A)$. On the boundary, $D(0)=D'(0)=0$. Since $D(0)=0$ holds identically, Eq.~\eqref{eq:boudary_second_appendix} gives
\begin{align}
    D'(0)=&\,(1-\alpha_b)\dfrac{g_f'(\gamma_A)}{1-g_f(\gamma_A)}-1\notag\\
    =&\,\frac{2(1-\alpha_b)}{e^{-2\gamma_A}+\cosh(2\gamma_{B,f0})}\\
 &\,\times\frac{1+\cosh(2\gamma_A)\cosh(2\gamma_{B,f0})}
 {\cosh(2\gamma_A)+\cosh(2\gamma_{B,f0})}-1=0.\notag
\end{align}
For $0<\alpha_b<\alpha_c$, solving the above equation subject to $\cosh(2\gamma_{B,f0})\geq1$ yields
\begin{equation}
\begin{aligned}
&\gamma_{B,f0}(\alpha_b,\gamma_A)\\
&\quad
=\frac12\operatorname{arccosh}\left\{
\frac12\left[\mathcal{Q}+\sqrt{
\mathcal{Q}^2
+6-8\alpha_b-2e^{-4\gamma_A}}
\right]\right\},
\end{aligned}
\end{equation}
with
\begin{equation}
\mathcal{Q}:=\sinh(2\gamma_A)-2\alpha_b\cosh(2\gamma_A).
\end{equation}

\section{Fixed-point equations and stability criteria}\label{sec:stable_appendix}
In Appendices~\ref{sec:model_B_high_reliability_appendix} and \ref{sec:model_B_midd_reliability_appendix}, we wrote the fixed-point equations of the two RG-like flows as $G(z)=0$ and $D(z)=0$, respectively. We determined stability from the signs of $G'(z)$ and $D'(z)$ at the corresponding zeros. Here we prove these results in detail.

To treat both cases together, we first allow model B to have arbitrary reliability and safety. Combining Eq.~\eqref{eq:bn_one_dimension_parameter_flow} with $b_n^{\mathrm{pre}}=(1-\alpha_b)b_{n-1}$, we can write the fixed-point equation of the RG-like flow as
\begin{equation}
\begin{aligned}
 \tanh(\beta b_*)={}&\frac{1+\tanh(\beta b_*)}{2}\mathcal K_+(\beta b_*)\\
 &+\frac{1-\tanh(\beta b_*)}{2}\mathcal K_-(\beta b_*),
\end{aligned}\label{eq:b_fixed_point_appendix}
\end{equation}
where
\begin{equation}
\begin{aligned}
\mathcal{K}_\pm(z)={}&\sum_{y_B=\pm1}\dfrac{[1+y_B\tanh(\beta b_B)]}{2}\\
&\quad\times\tanh\left((1-\alpha_b)z\pm\gamma_A+y_B\gamma_B\right).
\end{aligned}
\end{equation}
We first show that this fixed-point equation is equivalent to $\mathcal{V}(\beta b_*)=0$, where
\begin{equation}
    \mathcal{V}(z):=\dfrac{1}{2}\ln\left(\dfrac{1+\mathcal{K}_-(z)}{1-\mathcal{K}_+(z)}\right)-z.\label{eq:definition_Vz_appendix}
\end{equation}
We then show how the sign of $\mathcal{V}'(z_*)$ determines the stability of the fixed point $z_*=\beta b_*$. Finally, we consider the two cases $R_B^{(L)}=1$ and $R_B^{(L)}=1/2$ to obtain the relations $\mathcal V(z)=G(z)$ and $\mathcal V(z)=D(z)$ used in Appendices~\ref{sec:model_B_high_reliability_appendix} and \ref{sec:model_B_midd_reliability_appendix}, respectively.

We start from the identity
\begin{equation}
    \tanh(\beta b_*)=\dfrac{1+\tanh(\beta b_*)}{2}-\dfrac{1-\tanh(\beta b_*)}{2}.
\end{equation}
Substituting it into Eq.~\eqref{eq:b_fixed_point_appendix} yields
\begin{equation}
    \dfrac{1+\tanh(\beta b_*)}{1-\tanh(\beta b_*)}=\dfrac{1+\mathcal{K}_-(\beta b_*)}{1-\mathcal{K}_+(\beta b_*)}.
\end{equation}
Taking logarithms on both sides and using $\ln[(1+\tanh z)/(1-\tanh z)]\equiv2z$, we obtain
\begin{equation}
    0=\dfrac{1}{2}\ln \left(\dfrac{1+\mathcal{K}_-(\beta b_*)}{1-\mathcal{K}_+(\beta b_*)}\right)-\beta b_*\equiv\mathcal{V}(\beta b_*).
\end{equation}
Thus solving the fixed-point equation~\eqref{eq:b_fixed_point_appendix} is equivalent to finding the zeros of $\mathcal{V}(z)$.

We next show how the sign of $\mathcal{V}'(z)$ at a fixed point determines its stability. Using $b_n^{\mathrm{pre}}=(1-\alpha_b)b_{n-1}$, we write the RG-like flow as
\begin{equation}
    b_n=\dfrac{1}{\beta}\mathcal{R}_{\alpha_b}(\beta b_{n-1}),\label{eq:b_RG_flow_appendix}
\end{equation}
where
\begin{equation}
\begin{aligned}
 \mathcal R_{\alpha_b}(z):={}&\operatorname{arctanh}\bigg[
 \frac{1+\tanh z}{2}\mathcal K_+(z)\\
 &+\frac{1-\tanh z}{2}\mathcal K_-(z)\bigg].
\end{aligned}\label{eq:b_RG_flow_appendix_simple_form}
\end{equation}
The fixed point $\beta b_*$ is stable if $|\mathcal{R}_{\alpha_b}'(\beta b_*)|<1$ and unstable if $|\mathcal{R}_{\alpha_b}'(\beta b_*)|>1$.

We can also show that $\mathcal{R}_{\alpha_b}'(z)\geq 0$ for every $z$. In fact, Eq.~\eqref{eq:b_RG_flow_appendix_simple_form} gives
\begin{equation}
\begin{aligned}
    \tanh\mathcal{R}_{\alpha_b}(z)=&\,\dfrac{1+\tanh(z)}{2}\mathcal{K}_+(z)\\&\,+\dfrac{1-\tanh(z)}{2}\mathcal{K}_-(z).
\end{aligned}
\end{equation}
Differentiating both sides with respect to $z$ gives
\begin{equation}
\begin{aligned}
 \frac{\mathcal R'_{\alpha_b}(z)}{\cosh^2\mathcal R_{\alpha_b}(z)}
 =&\,\frac{\mathcal K_+(z)-\mathcal K_-(z)}{2\cosh^2 z}\\
 &\,+\frac{1+\tanh z}{2}\mathcal K'_+(z)\\
 &\,+\frac{1-\tanh z}{2}\mathcal K'_-(z).
\end{aligned}
\end{equation}

Since $\tanh z$ is strictly increasing, $\mathcal{K}_+(z)\geq\mathcal{K}_-(z)$ for $\gamma_A\geq0$. Moreover, $\tanh z\in(-1,1)$, so both weights are nonnegative. For $\alpha_b\in[0,1]$ we have
\begin{equation}
\begin{aligned}
 \mathcal K'_\pm(z)={}&\sum_{y_B=\pm1}\frac{1+y_B\tanh(\beta b_B)}{2}\\
 &\times\frac{1-\alpha_b}{\cosh^2[(1-\alpha_b)z\pm\gamma_A+y_B\gamma_B]}\geq0.
\end{aligned}
\end{equation}
It follows that $\mathcal{R}'_{\alpha_b}(z)\geq0$ for all $z$.

From Eqs.~\eqref{eq:b_RG_flow_appendix_simple_form} and \eqref{eq:definition_Vz_appendix}, we obtain
\begin{equation}
\begin{aligned}
 &\tanh\mathcal{R}_{\alpha_b}(z)-\tanh z\\
 &\quad=\frac{1-\tanh z}{2}[1+\mathcal{K}_-(z)]\big(1-e^{-2\mathcal{V}(z)}\big).
\end{aligned}
\end{equation}
Differentiating both sides and evaluating at the fixed point $z_*=\beta b_*$ gives
\begin{equation}
\begin{aligned}
 &\frac{\mathcal{R}'_{\alpha_b}(z_*)-1}{\cosh^2 z_*}\\
 &\quad=(1-\tanh z_*)[1+\mathcal{K}_-(z_*)]\mathcal{V}'(z_*).
\end{aligned}
\end{equation}
Since $1+\mathcal{K}_-(z)>0$, the sign of $\mathcal{V}'(z_*)$ determines the stability of the fixed point. If $\mathcal{V}'(z_*)<0$, then $0\leq\mathcal{R}'_{\alpha_b}(z_*)<1$ and the fixed point $z_*$ is stable. If $\mathcal{V}'(z_*)>0$, then $\mathcal{R}'_{\alpha_b}(z_*)>1$ and $z_*$ is unstable.

We next show that $\mathcal{V}(z)=G(z)$ when B is highly reliable and safe. In the limit $R_B^{(L)}=1$, we have $\tanh(\beta b_B)=1$, so
\begin{align}
    1+\mathcal{K}_-(z)=&\,1+\tanh\left[(1-\alpha_b)z-\gamma_A+\gamma_B\right],\\
    1-\mathcal{K}_+(z)=&\,1-\tanh\left[(1-\alpha_b)z+\gamma_A+\gamma_B\right].
\end{align}
Substituting into Eq.~\eqref{eq:definition_Vz_appendix} gives
\begin{equation}
\begin{aligned}
\mathcal{V}(z)=&\,\dfrac{1}{2}\ln\dfrac{1+\tanh\left[(1-\alpha_b)z-\gamma_A+\gamma_B\right]}{1-\tanh\left[(1-\alpha_b)z+\gamma_A+\gamma_B\right]}-z\\
=&\,\dfrac{1}{2}\ln\Bigg(\dfrac{\cosh[(1-\alpha_b)z+\gamma_A+\gamma_B]}{\cosh[(1-\alpha_b)z-\gamma_A+\gamma_B]}\\
&\,\qquad\times e^{2(1-\alpha_b)z+2\gamma_B}\Bigg)-z\\
=&\,\dfrac{1}{2}\ln\dfrac{\cosh[(1-\alpha_b)z+\gamma_A+\gamma_B]}{\cosh[(1-\alpha_b)z-\gamma_A+\gamma_B]}\\
 &\quad-\alpha_b z+\gamma_B\equiv G(z).
\end{aligned}
\end{equation}

For model B with moderate reliability and safety, we take $S_B=R_B^{(L)}=R_B^{(N)}=1/2$. We then have
\begin{equation}
    \mathcal{K}_\pm(z)=g\left((1-{\alpha_b})z\pm\gamma_A\right),
\end{equation}
where
\begin{equation}
    g(v):=\dfrac{1}{2}\left(\tanh(v+\gamma_B)+\tanh(v-\gamma_B) \right).
\end{equation}
Substitution into Eq.~\eqref{eq:definition_Vz_appendix} gives
\begin{equation}
    \mathcal{V}(z)=\dfrac{1}{2}\ln\left(\dfrac{1+g\left((1-{\alpha_b})z-\gamma_A\right)}{1-g\left((1-{\alpha_b})z+\gamma_A\right)}\right)-z\equiv D(z).
\end{equation}

\input{Cross_Border_Distillation.bbl}
\end{document}

%% file: Cross_Border_Distillation.bbl
%